\documentclass{article}
\usepackage{iclr2027_conference,times}
\iclrfinalcopy

\usepackage{bm}
\usepackage{amsthm}
\usepackage{amsmath,amssymb,amsfonts}
\usepackage{thmtools,thm-restate}
\usepackage{array,booktabs,multirow,tabularx,makecell}
\usepackage{listings,graphicx,enumitem}
\usepackage{algorithm,algorithmic}
\usepackage[most]{tcolorbox}
\usepackage{pifont}

\newtcolorbox{promptbox}[1][]{
    enhanced,
    colback=gray!4!white,
    colframe=gray!60!black,
    fonttitle=\bfseries\small,
    title=#1,
    arc=1.5mm,
    boxrule=0.6pt,
    left=8pt, right=8pt,
    top=6pt, bottom=6pt,
    fontupper=\small,
    parbox=false
}

\newcommand{\cmark}{\ding{51}}
\newcommand{\xmark}{\ding{55}}

\usepackage{amsmath,amsfonts,bm}

\def\eqref#1{equation~\ref{#1}}

\def\1{\bm{1}}

\DeclareMathAlphabet{\mathsfit}{\encodingdefault}{\sfdefault}{m}{sl}
\SetMathAlphabet{\mathsfit}{bold}{\encodingdefault}{\sfdefault}{bx}{n}

\usepackage{hyperref}
\usepackage{url}

\newcommand{\paperTitle}{LCPO: Towards Addressing Reward Degeneration in Direct Preference Optimization}
\hypersetup{
    hidelinks,
    pdftitle={\paperTitle},
    pdfauthor={Chen Yang, Pengbo Zhang, Yue Liu}
}

\title{\fontsize{16}{19}\selectfont\raggedright\paperTitle}
\author{%
    Chen Yang, Pengbo Zhang\textsuperscript{\ddag}, Yue Liu\textsuperscript{\S}\\
    Amap, Alibaba Group\\
    \texttt{\{yc403325, pengbo.zpb, yue.liu\}@alibaba-inc.com}
}

\begin{document}
\maketitle
\lhead{Preprint}

\begingroup
  \renewcommand{\thefootnote}{\fnsymbol{footnote}}
  \footnotetext[3]{Project lead. \textsuperscript{\S}Corresponding author.}
\endgroup

\begin{abstract}
Direct Preference Optimization (DPO) and its variants are widely used for preference alignment in large language models. However, prior work has shown that DPO often suffers from reward degeneration during training, where the implicit rewards of both chosen and rejected responses drift into extremely negative regions. In this paper, we analyze this phenomenon through the lens of reward margin and reward level. We show that DPO enlarges the reward margin but provides no lower-bound control along the reward-level direction. Consequently, once optimization enters a low-level region, vanilla DPO has no intrinsic mechanism to restore the reward level. We further show that pairwise preference data do not identify the absolute reward value, so correcting reward degeneration necessarily requires introducing additional priors. This motivates us to formulate degeneration correction as a prior design problem. Under this view, we propose three design principles for such priors: level-active, target-preserving, and calibration-free. Guided by these principles, we introduce Level-Constrained Preference Optimization (LCPO), a simple and general solution that imposes a relational constraint between chosen and rejected rewards to counteract reward-level collapse.
Empirical results on representative benchmarks show that LCPO effectively mitigates reward degeneration and consistently outperforms existing baselines.
\end{abstract}

\section{Introduction}
Aligning large language models (LLMs) with human preferences is a central goal of modern language model training~\citep{ziegler2019fine, wang2023making, stiennon2020learning, achiam2023gpt}. While Reinforcement Learning from Human Feedback (RLHF)~\citep{christiano2017deep} has long been the dominant paradigm, Direct Preference Optimization (DPO)~\citep{rafailov2023direct} and its variants have recently emerged as attractive alternatives due to their simplicity and strong empirical performance. By avoiding explicit reward-model training and reinforcement learning, DPO has been widely adopted across a range of preference alignment settings. However, as DPO is increasingly used in practice, a recurring training pathology has also become apparent: although the preference gap between chosen and rejected responses continues to widen, the implicit rewards of both responses often drift downward simultaneously, sometimes reaching extremely negative values. In this paper, we refer to this phenomenon---where the reward margin increases while the overall reward level collapses---as \emph{reward degeneration}.

Reward degeneration is not merely an isolated empirical anomaly. A growing body of work has examined this issue from different perspectives and proposed diverse remedies, including likelihood constraints~\citep{xu2024contrastive, pang2024iterative}, zero-point anchoring~\citep{pal2024smaug, d2025anchored}, calibrated objectives~\citep{azar2024general, xiao2024cal}, and other auxiliary regularizations to mitigate downward reward drift during training. However, these methods also reflect substantially different assumptions about how reward degeneration should be corrected. This raises a fundamental question that remains largely unexplored: what kind of correction is actually consistent with the structural properties of reward degeneration under pairwise preference learning?

To address this question, we revisit preference optimization through the lens of \emph{reward margin} and \emph{reward level}. The former captures the relative preference gap between chosen and rejected responses, while the latter characterizes the overall vertical placement of their implicit rewards. Under this decomposition, DPO explicitly drives margin growth but exerts only a one-sided influence on reward level: as the margin increases, the feasible upper bound of the reward level is progressively compressed, yet the objective provides no corresponding lower-bound protection. This asymmetry reveals a core limitation of vanilla DPO: once training enters a low-level region, the objective has no intrinsic mechanism to restore the reward level. We further show that the absolute reward value is non-identifiable from pairwise preference data: such data constrain only the relative difference between chosen and rejected responses, but do not determine the absolute offset of the reward function. As a result, no correction for reward degeneration can be uniquely inferred from the data alone; any such correction must inevitably introduce additional priors. This suggests that correcting reward degeneration is fundamentally a prior design problem.

Based on these observations, we propose three key design principles for such priors: (1) \emph{level-active}, meaning that the correction should provide explicit pressure along the reward-level direction; (2) \emph{target-preserving}, meaning that it should mitigate degeneration without redefining the original DPO objective; and (3) \emph{calibration-free}, meaning that it should avoid tying the non-identifiable absolute reward value to an externally specified baseline. Guided by these principles, we introduce \emph{Level-Constrained Preference Optimization} (LCPO), which adds a relational constraint between the implicit rewards of chosen and rejected responses to correct reward-level collapse without imposing externally calibrated absolute targets. We systematically evaluate LCPO across representative preference alignment benchmarks, including instruction-following~\citep{cui2023ultrafeedback} and summarization~\citep{volske2017tl}, under diverse model architectures and scales. Experimental results show that LCPO not only substantially mitigates reward degeneration, but also consistently delivers robust performance gains over strong baselines.

Our contributions are threefold: (i) we provide a margin-level analysis of DPO and identify a structural asymmetry in reward-level control; (ii) we show that degeneration correction is fundamentally a prior design problem and derive three design principles; and (iii) we introduce LCPO and show that it substantially mitigates reward degeneration while improving downstream alignment performance.


\section{Related Work}

Preference alignment has traditionally been dominated by RLHF~\citep{ziegler2019fine, bai2022training, ouyang2022training}, which typically follows a two-stage pipeline: a reward model is first learned from preference data, and the policy is then optimized with reinforcement learning algorithms such as PPO~\citep{schulman2017proximal}. DPO~\citep{rafailov2023direct} recasts this process into a closed-form preference optimization objective, avoiding explicit reward-model training and reinforcement learning. Since its introduction, a large body of work has extended DPO to address issues such as data bias~\citep{meng2024simpo, park2024disentangling, chowdhury2024provably}, hyperparameter sensitivity~\citep{lee2026kl, chai2026adaptive}, and theoretical generalizations~\citep{chen2024noise, ethayarajh2024kto, zeng2024token}.
Among these developments, a recurring failure mode has been widely observed: the implicit rewards of both chosen and rejected responses may drift into extremely negative regions during training, often harming optimization stability and alignment performance~\citep{feng2024towards, pang2024iterative, chen2026towards, yuan2025common, razin2025unintentional, yang2025dpo}. This issue has been discussed under various names in prior work, including \emph{likelihood displacement}~\citep{razin2025unintentional}, \emph{squeezing effect}~\citep{ren2025learning}, \emph{response suppression}~\citep{chen2026towards}, and \emph{reward scale mismatch}~\citep{xiao2024cal}. For clarity and consistency, we refer to this phenomenon throughout the paper as \emph{reward degeneration}.

Some prior studies~\citep{yuan2025common, razin2025unintentional, feng2024towards} have attempted to explain the causes of reward degeneration from the perspective of optimization dynamics.
A larger body of work, however, has focused on the practical question of how to mitigate this issue during training.
For example, RPO~\citep{pang2024iterative} and CPO~\citep{xu2024contrastive} introduce negative log-likelihood (NLL) regularization on the chosen responses; DPOP~\citep{pal2024smaug} and APO-zero~\citep{d2025anchored} penalize or anchor implicit rewards relative to a zero baseline; and IPO~\citep{azar2024general} and Cal-DPO~\citep{xiao2024cal} constrain rewards or margins around calibrated target values. These methods differ substantially in how they regularize the reward landscape, reflecting different implicit assumptions about how degeneration should be corrected. In contrast, our work analyzes preference optimization through the lens of reward margin and reward level, and frames degeneration correction as a prior design problem under pairwise preference learning.

\section{Method}
\subsection{Preliminaries}

The standard RLHF objective~\citep{jaques2017sequence, rafailov2023direct} is formulated as
\begin{equation}
\label{eq:rlhf}
\max_{\pi_\theta}\ 
\mathbb{E}_{x \sim \mathcal{D}}
\left[
\mathbb{E}_{y \sim \pi_\theta(\cdot \mid x)} [r(x,y)]
- \beta\, \mathbb{D}_{\mathrm{KL}}
\bigl(
\pi_\theta(\cdot \mid x)\,\|\,\pi_{\mathrm{ref}}(\cdot \mid x)
\bigr)
\right],
\end{equation}
where $x$ and $y$ denote the prompt and response, respectively. Here, $\pi_\theta$ denotes the policy model to be aligned, $\pi_{\mathrm{ref}}$ the reference model, $r(x,y)$ the ground-truth reward function reflecting human preferences, and $\beta > 0$ a hyperparameter controlling the KL regularization strength.

Following prior work~\citep{korbak2022reinforcement, go2023aligning}, the optimal policy $\pi^*$ under Equation~\ref{eq:rlhf} satisfies
\begin{equation}
\label{eq:optimal}
\pi^*(y \mid x)
=
\frac{1}{Z(x)}\,
\pi_{\mathrm{ref}}(y \mid x)
\exp\!\left(\frac{r(x,y)}{\beta}\right),
\end{equation}
where $Z(x) = \sum_y \pi_{\mathrm{ref}}(y \mid x) \exp\bigl(r(x,y)/\beta\bigr)$ is the partition function.

Given a prompt $x$ and a pair of responses $(y_w, y_l)$, human preference is typically parameterized via the Bradley-Terry (BT) model~\citep{bradley1952rank}:
\begin{equation}
p(y_w \succ y_l \mid x)
=
\sigma\bigl(r(x,y_w) - r(x,y_l)\bigr),
\end{equation}
where $\sigma(\cdot)$ is the sigmoid function. By re-expressing $r(x,y)$ from Equation~\ref{eq:optimal} and substituting it into the BT model, the partition function $Z(x)$ cancels out. Consequently, DPO~\citep{rafailov2023direct} reparameterizes the reward with an implicit reward model $r_\theta$:
\begin{equation}
\label{eq:implicit}
r_\theta(x,y)
=
\beta \log \frac{\pi_\theta(y \mid x)}{\pi_{\mathrm{ref}}(y \mid x)}.
\end{equation}

Optimizing the maximum likelihood objective on the preference dataset $\mathcal{D}$ yields the DPO loss:
\begin{equation}
\label{eq:dpo_loss}
\mathcal{L}_{\mathrm{DPO}}(\theta)
=
- \mathbb{E}_{(x,y_w,y_l)\sim\mathcal{D}}
\left[
\log \sigma\!\bigl(r_\theta(x,y_w) - r_\theta(x,y_l)\bigr)
\right].
\end{equation}

In this work, we decouple the implicit reward pair into the reward margin $u_\theta$ and the reward level $v_\theta$, defined respectively as
\begin{equation}
\label{eq:u-v}
u_\theta(x,y_w,y_l)
=
r_\theta(x,y_w) - r_\theta(x,y_l),
\qquad
v_\theta(x,y_w,y_l)
=
r_\theta(x,y_w) + r_\theta(x,y_l).
\end{equation}
Under this formulation, the DPO loss can be expressed as
\begin{equation}
\label{eq:dpo_loss_u}
\mathcal{L}_{\mathrm{DPO}}(\theta)
=
- \mathbb{E}_{(x,y_w,y_l)\sim\mathcal{D}}
\left[
\log \sigma\!\bigl(u_\theta(x,y_w,y_l)\bigr)
\right].
\end{equation}

\subsection{Margin-Level Analysis of DPO}

As established in Equation~\ref{eq:dpo_loss_u}, the DPO loss depends only on the reward margin $u_\theta$ and places no explicit constraint on the reward level $v_\theta$. Nevertheless, because the implicit rewards are induced by normalized policy probabilities, the margin and level are structurally coupled through the following upper bound.

\begin{restatable}{proposition}{propone}
\label{prop:upper_bound}
Let $u_\theta$ and $v_\theta$ be defined as in Equation~\ref{eq:u-v}. Then, for any preference pair $(x, y_w, y_l)$,
\begin{equation}
    v_\theta \le -u_\theta + C(x, y_w),
\end{equation}
where $C(x, y_w) = -2\beta \log \pi_{\mathrm{ref}}(y_w \mid x)$ is a constant independent of $\theta$.
\end{restatable}

The proof is provided in Appendix~\ref{apdx:proof}. Proposition~\ref{prop:upper_bound} shows that increasing the margin $u_\theta$ linearly lowers an upper bound on the feasible reward level $v_\theta$. This observation highlights a one-sided asymmetry in how DPO interacts with reward level:
\begin{itemize}[leftmargin=*]
    \item \textbf{Upper-bound restriction:} as the margin increases, the feasible upper bound of the reward level is progressively compressed.
    \item \textbf{No explicit lower-bound control:} the DPO objective contains no corresponding lower bound or direct level-wise term that penalizes the downward drift of $v_\theta$.
\end{itemize}

Importantly, this is an objective-level and geometry-level observation rather than a complete characterization of finite-step optimization dynamics under neural parameterization. Still, it suggests a structural vulnerability of vanilla DPO to reward degeneration: although DPO explicitly encourages margin growth, it does not directly distinguish between optimization states that achieve a similar reward margin at different absolute reward values. In particular, if training moves into a low-level region, the DPO objective by itself does not provide an explicit level-targeting signal that prefers a higher reward level over a lower one when the margin is held fixed. In this sense, standard DPO does not explicitly regulate or restore the reward level.

A natural question is then how the reward level should be stabilized or corrected once such degeneration occurs. As we show next, pairwise preference data alone do not identify the absolute offset of the reward function. This means that any method that explicitly selects, stabilizes, or restores the reward level beyond relative differences must rely on additional modeling assumptions or inductive biases beyond pairwise comparisons alone. By substituting Equation~\ref{eq:optimal} into Equation~\ref{eq:implicit}, the optimal implicit reward satisfies
\begin{equation}
    r_\theta^*(x, y) = r(x, y) - \beta \log Z(x).
\end{equation}
This expression shows that the optimal implicit reward differs from the underlying reward by the prompt-dependent normalization term $\beta \log Z(x)$. Although $Z(x)$ cannot be identified separately from pairwise preference data, an additive shift in the underlying reward changes this term by the same amount, leaving $r_\theta^*(x,y)$ unchanged. The relevant underdetermination for reward-level correction is that the DPO objective directly constrains the margins of observed preference pairs, but not the common level of their policy-induced implicit rewards across policies.

Therefore, from the perspective of DPO training on observed preference pairs, correcting reward degeneration requires an additional choice about how to regulate the implicit reward level. Pairwise margins alone do not determine the common level of chosen and rejected implicit rewards across policies, even though the origin of the implicit reward is fixed once the policy and reference model are specified. As a result, different methods for preventing or alleviating reward degeneration encode different assumptions, biases, or priors for controlling this policy-induced direction. Under this view, the diversity of existing remedies can be understood as reflecting different prior choices for handling the reward level.

\subsection{Principles for Prior Design}

The previous analysis suggests that correcting reward degeneration involves introducing additional assumptions or inductive biases over the non-identifiable reward-level direction. This motivates viewing degeneration correction as a prior design problem. If the goal is to mitigate reward degeneration while introducing as little additional structure as possible beyond what pairwise preference data support, we propose the following three design principles.

\paragraph{Level-Active.}
A correction prior should be \emph{level-active}, meaning that it should provide an explicit optimization signal along the reward-level direction. Since the DPO objective depends only on the margin and is invariant to the level, it offers no direct corrective signal when the level drifts into an undesirable region. Therefore, a method that acts only on the margin may leave the level direction effectively unregulated. From this perspective, a well-matched correction should exert explicit level-wise pressure when the reward level becomes too low.

\paragraph{Target-Preserving.}
A correction prior should be \emph{target-preserving}, meaning that it should not alter the original DPO objective unless correction is actually required. In this work, this means that the training objective reduces exactly to standard DPO whenever the prior-induced correction is inactive, and only departs from DPO when the optimization trajectory violates the feasibility condition associated with reward degeneration. Thus, target preservation refers to preserving the original DPO objective outside degenerate regions, rather than permanently replacing it with a different optimization target. This does not imply that globally modified objectives are invalid, but it makes target-preserving corrections especially appealing when the goal is to stay as close as possible to the original DPO optimization behavior whenever no intervention is needed.


\paragraph{Calibration-Free.}
A correction prior should also be \emph{calibration-free}, meaning that it should avoid tying implicit rewards to externally specified absolute baselines or fixed target values. Under pairwise preference supervision, the underlying reward is identifiable only up to a prompt-dependent additive shift, so pairwise data alone do not uniquely justify any externally chosen absolute reward gauge. For this reason, calibration-free formulations provide a conservative design choice: they express correction through relations internal to the chosen--rejected pair without introducing an additional externally chosen absolute target, rather than through externally imposed absolute gauges. Here, \emph{calibration-free} does not mean invariance to arbitrary additive shifts of the implicit reward; we provide further discussion distinguishing calibration-free from shift-invariance in Appendix~\ref{app:calibration_shift}.

\begin{table}[t]
\centering
\small
\caption{Comparison of representative methods for mitigating reward degeneration under the proposed prior design principles. This comparison is intended to characterize the type of inductive bias introduced by each method, rather than to serve as an absolute judgment of method quality.}
\label{tab:prior-principles}
\begin{tabular}{lccc}
\toprule
Method & Level-Active & Target-Preserving & Calibration-Free \\
\midrule
DPO+NLL~\citep{pang2024iterative, xu2024contrastive} & \cmark & \xmark & \cmark \\
DPOP~\citep{pal2024smaug}                           & \cmark & \cmark & \xmark \\
IPO~\citep{azar2024general}                        & \xmark & \xmark & \cmark \\
APO-zero~\citep{d2025anchored}                     & \cmark & \xmark & \xmark \\
Cal-DPO~\citep{xiao2024cal}                        & \cmark & \xmark & \xmark \\
\bottomrule
\end{tabular}
\end{table}

Based on these principles, we examine several representative methods for mitigating reward degeneration. As summarized in Table~\ref{tab:prior-principles}, existing remedies can be interpreted as making different prior choices, each reflecting a different trade-off under this design lens. We note that not satisfying one or more of these principles does not mean that a method is inherently unreasonable or ineffective. Because degeneration correction is underdetermined from pairwise preference data alone, different priors may be appropriate under different modeling assumptions or practical goals. In this work, these principles serve as a conservative and structurally grounded framework for reasoning about degeneration correction while keeping additional assumptions minimal. This perspective motivates us to propose a new method that satisfies all three principles.

\subsection{Level-Constrained Preference Optimization}
\label{subsec:lcpo}

Guided by the three prior design principles above, we introduce \emph{Level-Constrained Preference Optimization} (LCPO), a simple solution to reward degeneration derived from the preceding analysis. LCPO is not the only formulation compatible with these principles; rather, it serves as a minimal and geometrically transparent instantiation.

The central idea of LCPO is to complement vanilla DPO with an explicit constraint along the reward-level direction. In the margin-level view, DPO enlarges the reward margin but provides no lower-bound protection once the reward level drifts into a degenerate region. LCPO addresses this gap by introducing a feasibility boundary in the $(u,v)$ plane, yielding the following constrained preference optimization problem:
\begin{equation}
\label{eq:constrained_opt}
\begin{aligned}
\min_{\theta}\quad 
& - \mathbb{E}_{(x,y_w,y_l)\sim \mathcal{D}}
\left[\log \sigma\bigl(u_\theta(x,y_w,y_l)\bigr)\right] \\
\text{s.t.}\quad 
& \mathbb{E}_{(x,y_w,y_l)\sim \mathcal{D}}
\left[v_\theta(x,y_w,y_l) + k\,u_\theta(x,y_w,y_l)\right] \ge 0.
\end{aligned}
\end{equation}

The geometric intuition of this linear boundary is straightforward: while the reward level $v$ is allowed to decrease as the margin $u$ grows, its downward drift is controlled relative to the achieved margin through the slope parameter $k$. This constraint directly targets reward-level collapse while still allowing continued margin growth.

\begin{figure}[t]
    \centering
    \includegraphics[width=0.9\textwidth]{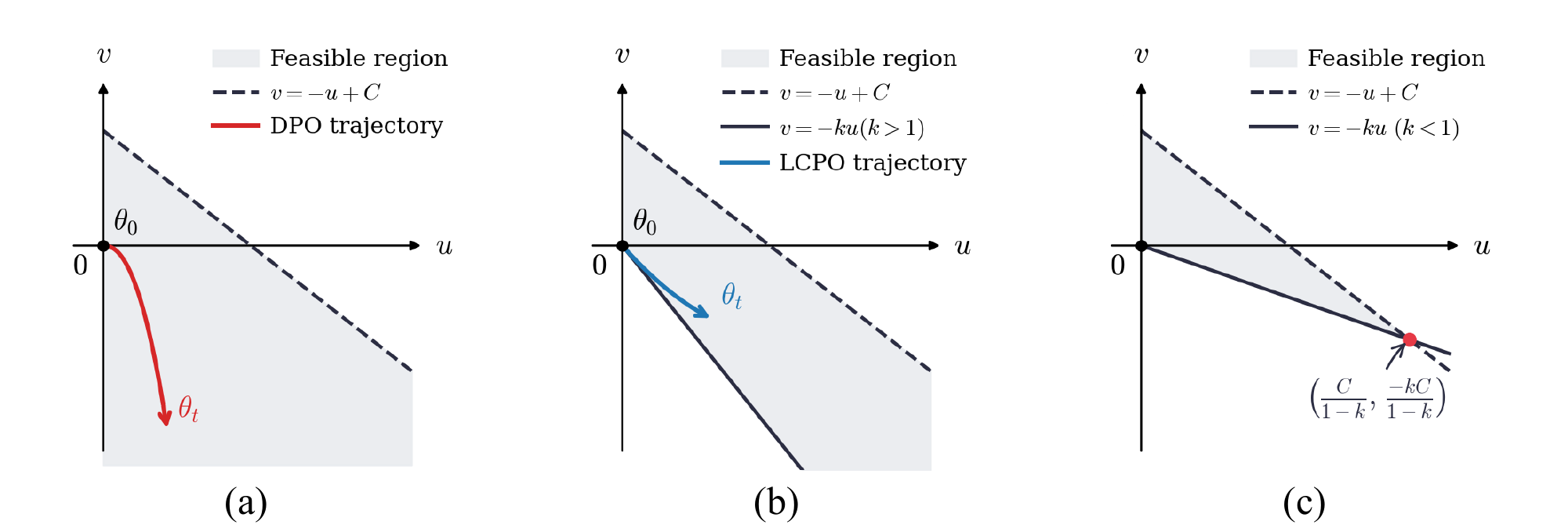}
    \caption{Geometric illustration of reward degeneration and level-constrained correction in the margin-level plane. \textbf{(a)} Under vanilla DPO, optimization can continue to increase the reward margin while the reward level drifts into a low-level region, reflecting the absence of lower-bound protection. \textbf{(b)} LCPO introduces a feasibility boundary that prevents further downward drift of the reward level while still allowing margin growth within the valid region. \textbf{(c)} When $k < 1$, the boundary intersects the intrinsic probability-induced upper bound in the valid region $u>0$, showing that such a choice imposes an invalid external restriction on the feasible $(u,v)$ domain.}
    \label{fig:method}
\end{figure}

Importantly, the admissible range of the slope parameter $k$ is not arbitrary; it is jointly constrained by the geometric structure of the feasible $(u,v)$ region and the prior design principles above. When $k=1$, the constraint simplifies to $\mathbb{E}\bigl[r_\theta(x,y_w)\bigr] \ge 0$, which explicitly imposes a zero-valued target on the chosen implicit reward and therefore violates our calibration-free design principle. As further illustrated in Figure~\ref{fig:method}, when $k<1$, the resulting boundary intersects the intrinsic probability-induced upper bound within the valid region $u>0$, thereby imposing a hard upper bound on the achievable reward margin. Since preference optimization is intended to encourage margin growth rather than cap it, such a choice introduces an external restriction that contradicts the original optimization goal. Therefore, we require $k \in (1, +\infty)$.

Within this range, $k$ controls the strength of the restorative prior: a smaller $k$ imposes tighter protection against level collapse, whereas a larger $k$ yields a more relaxed intervention. In the asymptotic limit $k \to \infty$, the constraint reduces to $\mathbb{E}[u_\theta] \ge 0$, so the additional level-wise restriction vanishes and LCPO approaches vanilla DPO.

By substituting the definitions of $u_\theta$ and $v_\theta$ from Equation~\ref{eq:u-v}, the constrained optimization problem in Equation~\ref{eq:constrained_opt} can be rewritten in a purely reward-relational form:
\begin{equation}
\begin{aligned}
\min_{\theta}\quad 
& - \mathbb{E}_{(x,y_w,y_l)\sim \mathcal{D}}
\left[\log \sigma\bigl(r_\theta(x,y_w) - r_\theta(x,y_l)\bigr)\right] \\
\text{s.t.}\quad 
& \mathbb{E}_{(x,y_w,y_l)\sim \mathcal{D}}
\left[\gamma\, r_\theta(x,y_l) - r_\theta(x,y_w)\right] \le 0,
\end{aligned}
\end{equation}
where $\gamma = \frac{k-1}{k+1} \in (0,1)$ is the reparameterized constraint coefficient induced by $k$.

To obtain a practical training objective, we adopt a penalty-function formulation with a hinge surrogate and derive the LCPO loss:
\begin{equation}
\label{eq:lcpo_loss}
\mathcal{L}_{\mathrm{LCPO}}(\theta)
=
\mathcal{L}_{\mathrm{DPO}}(\theta)
+
\lambda\,
\max\left(
0,\,
\mathbb{E}_{(x,y_w,y_l)\sim\mathcal D}
\left[
\gamma\,r_\theta(x,y_l)-r_\theta(x,y_w)
\right]
\right),
\end{equation}
where $\lambda > 0$ denotes the penalty coefficient.

This objective satisfies all three prior design principles. First, when the reward level drifts too far downward relative to the achieved margin, the penalty becomes active and injects an explicit corrective signal along the level direction, making LCPO level-active. Second, as long as the optimization trajectory remains within the feasible region, the hinge term vanishes and the objective reduces exactly to DPO, making LCPO target-preserving. Third, the correction term depends only on the internal relation between chosen and rejected rewards through the coefficient $\gamma$, without enforcing any zero-point baseline or externally specified absolute target, making LCPO calibration-free.
We provide a complementary gradient analysis of the active LCPO penalty in Appendix~\ref{app:lcpo_gradient_analysis}.

Consequently, LCPO provides a targeted and minimally intrusive correction to reward degeneration: it intervenes only when the optimization trajectory enters a degenerate low-level region, and otherwise preserves the original preference optimization behavior of DPO.

\section{Experiments}


\paragraph{Baselines.}
We compare LCPO against a diverse set of representative preference optimization baselines, including DPO~\citep{rafailov2023direct}, DPO+NLL~\citep{pang2024iterative, xu2024contrastive}, DPOP~\citep{pal2024smaug}, IPO~\citep{azar2024general}, APO-zero~\citep{d2025anchored}, and Cal-DPO~\citep{xiao2024cal}. These baselines cover the main intervention families proposed for mitigating reward degeneration, including likelihood regularization, anchor-based reward shaping, and explicit reward calibration. We adopt Qwen2.5-7B-Instruct~\citep{qwen2025qwen25technicalreport} as the primary backbone. To ensure a fair comparison, we first fine-tune it on chosen responses to obtain a standardized SFT checkpoint, from which all preference optimization methods are initialized. All methods share the same general training hyperparameters, such as learning rate and batch size, while method-specific hyperparameters are separately tuned within reasonable ranges to ensure competitive performance. Comprehensive implementation and hyperparameter details are provided in Appendix~\ref{apdx:details}.

\paragraph{Benchmarks.}
We evaluate LCPO on two representative preference alignment benchmarks. UltraFeedback~\citep{cui2023ultrafeedback} is used for general instruction-following. Models trained on this dataset are evaluated on AlpacaEval-2.0~\citep{dubois2024length}, where we report both the raw win rate (WR) and the length-controlled win rate (LC) against GPT-4-Turbo. TL;DR~\citep{volske2017tl} serves as a complementary summarization benchmark. Following standard protocols, we conduct pairwise evaluations with GPT-4o on the test set and report win rates against both the dataset's ground-truth chosen responses and the original SFT outputs. In addition to downstream generation quality, we track the test-set implicit rewards for both chosen and rejected responses ($r_w$ and $r_l$) to directly assess whether reward degeneration is mitigated during training. Additional results across diverse model families and scales are provided in Appendix~\ref{apdx:further}.

\subsection{Main Results}

\begin{table}[htbp]
\centering
\small
\caption{Comparison of different preference optimization methods on UltraFeedback and TL;DR. Best results are in \textbf{bold}, and second-best results are \underline{underlined}.}
\label{tab:main}
\resizebox{\textwidth}{!}{
\begin{tabular}{lcccccccc}
\toprule
\multirow{2}{*}{\textbf{Method}} & \multicolumn{4}{c}{\textbf{UltraFeedback}} & \multicolumn{4}{c}{\textbf{TL;DR}} \\
\cmidrule(lr){2-5} \cmidrule(lr){6-9}
& $r_w$ & $r_l$ & WR (\%) & LC (\%) & $r_w$ & $r_l$ & vs. chosen (\%) & vs. SFT (\%) \\
\midrule
SFT      & ---    & ---    & 32.8          & 33.5          & ---   & ---   & 46.5          & ---  \\
DPO      & -12.58 & -19.12 & 34.1          & 34.7          & -4.78 & -6.31 & 44.5          & 48.4 \\
DPO+NLL  & 1.05   & -3.53  & 39.1          & 38.4          & 0.09  & -0.51 & 55.2          & 60.3 \\
DPOP     & 0.69   & -3.68  & \underline{39.5} & \underline{39.1} & 0.17  & -1.29 & 52.3          & 56.0 \\
IPO      & -0.77  & -1.15  & 34.6          & 33.2          & -0.59 & -0.73 & 43.9          & 47.7 \\
APO-zero & 0.81   & -6.21  & 38.6          & 37.0          & 0.08  & -2.52 & \underline{60.5} & \underline{65.2} \\
Cal-DPO  & 0.12   & -0.15  & 36.4          & 36.3          & 0.08  & -0.13 & 49.1          & 54.7 \\
LCPO     & -0.46  & -4.32  & \textbf{41.4} & \textbf{41.8} & -0.23 & -1.76 & \textbf{68.4} & \textbf{74.8} \\
\bottomrule
\end{tabular}
}
\end{table}

Table~\ref{tab:main} presents the main results on two representative preference optimization benchmarks: UltraFeedback, evaluated on AlpacaEval-2.0, and TL;DR, evaluated via GPT-4o pairwise comparison. Across both benchmarks, LCPO achieves the best overall performance among all competing methods. On UltraFeedback, LCPO attains the highest raw win rate and length-controlled win rate, reaching $41.4\%$ and $41.8\%$, respectively. On TL;DR, LCPO again delivers substantial gains, achieving a $68.4\%$ win rate against the ground-truth chosen responses and $74.8\%$ against the initial SFT baseline. These results show that mitigating reward degeneration can translate into substantial improvements in downstream alignment quality.

The direct contrast between LCPO and vanilla DPO most clearly illustrates the necessity of our approach. As shown in Table~\ref{tab:main}, DPO exhibits severe reward degeneration on both benchmarks: on UltraFeedback, the implicit rewards of both chosen and rejected responses collapse into extremely negative values ($r_w=-12.58$, $r_l=-19.12$), and a similar collapse appears on TL;DR ($r_w=-4.78$, $r_l=-6.31$). Consequently, despite continuing to enlarge the reward margin, DPO yields only modest gains over SFT, suggesting that uncontrolled reward-level collapse can substantially harm generation quality. In contrast, LCPO significantly outperforms DPO across all evaluation metrics while maintaining a substantially more stable reward profile.

\begin{figure}[t]
    \centering
    \includegraphics[width=\textwidth]{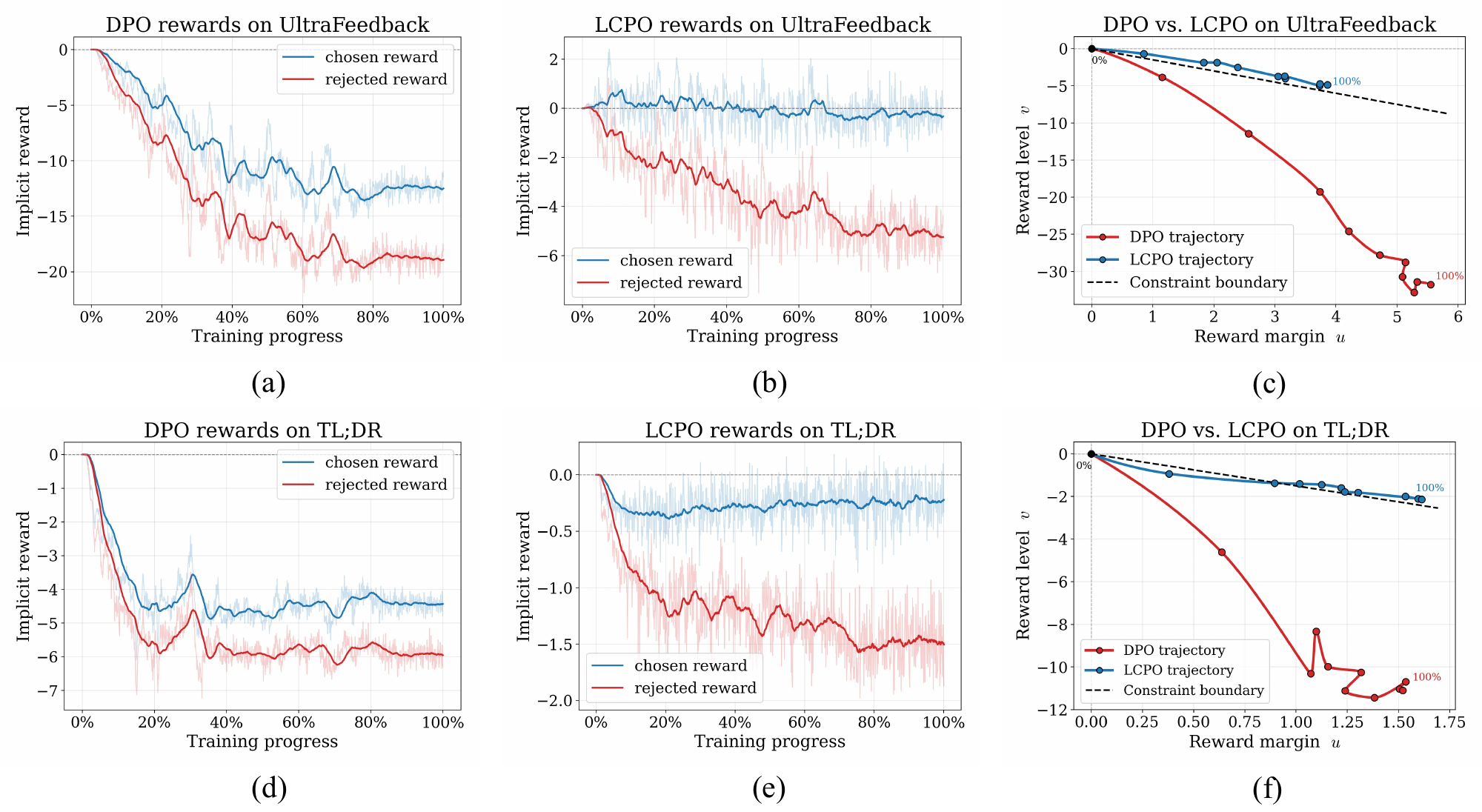}
    \caption{Training dynamics of DPO and LCPO on UltraFeedback (top row) and TL;DR (bottom row). 
    \textbf{(a, b, d, e)} Implicit rewards of chosen and rejected responses over training. 
    \textbf{(c, f)} Optimization trajectories in the margin-level plane, where each point corresponds to the test-set reward margin and level measured every 10\% of training progress.}
    \label{fig:main}
\end{figure}

This dynamic is further visualized in Figure~\ref{fig:main}. In the training reward curves, DPO exhibits a continuous, entangled downward collapse of both chosen and rejected rewards, whereas LCPO effectively arrests this trend. In the $(u,v)$ phase plane, the optimization trajectory of DPO drifts steadily into the low-level degenerate region, whereas LCPO prevents such drift by enforcing the level constraint. These dynamics indicate that LCPO improves alignment quality by correcting the level-wise pathology left uncontrolled by vanilla DPO.

Compared to other baselines, LCPO also highlights that not all remedies for reward degeneration operate in the same way. IPO, for instance, provides no corrective pressure along the reward-level direction; instead, it mainly limits further margin growth, which can delay but does not fundamentally prevent downward reward-level drift. By contrast, most other baselines mitigate degeneration by implicitly or explicitly pushing the chosen reward upward, through likelihood regularization, zero-point anchoring, or calibrated target values. While such strategies can alleviate reward degeneration, they also introduce externally specified priors on the absolute reward value, which is non-identifiable from preference data. Importantly, our results show that neither a higher nor a non-negative chosen reward is sufficient on its own for stronger downstream performance. LCPO differs from these methods by imposing a relative level constraint without restricting the sign of the implicit rewards or hard-coding absolute reward targets. Consistent with this design, LCPO achieves the best overall alignment performance even though its chosen reward remains slightly negative, showing that effective degeneration correction does not require artificially enforcing reward positivity.

In summary, our results lend empirical support to the proposed design principles. In particular, they suggest that reward-degeneration mitigation can benefit from a prior that is level-active, target-preserving, and calibration-free. Consistent with these principles, LCPO substantially mitigates reward degeneration and delivers robust performance gains over existing baselines.

\subsection{Ablation Study}

We conduct ablation studies on UltraFeedback to examine the roles of the two key hyperparameters in LCPO: the constraint coefficient $\gamma$ and the penalty weight $\lambda$. We analyze how they affect downstream alignment performance, test-set reward statistics, and optimization trajectories.

\begin{figure}[t]
    \centering
    \includegraphics[width=\textwidth]{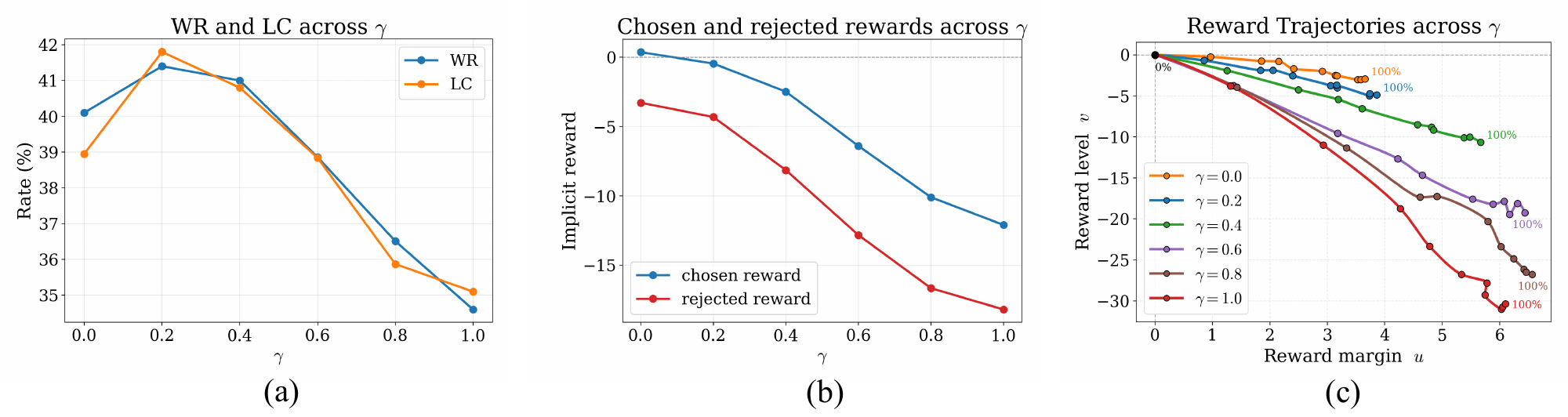}
    \caption{Ablation of the constraint coefficient $\gamma$ on UltraFeedback. \textbf{(a)} Downstream win rate (WR) and length-controlled win rate (LC) on AlpacaEval-2.0. \textbf{(b)} Test-set implicit rewards ($r_w$ and $r_l$). \textbf{(c)} Optimization trajectories in the margin-level plane.}
    \label{fig:gamma}
\end{figure}


\paragraph{Constraint coefficient $\gamma$.}
We evaluate the performance of LCPO across a wide range of values $\gamma \in \{0.0, 0.2, 0.4, 0.6, 0.8, 1.0\}$. As shown in Figure~\ref{fig:gamma}, $\gamma$ plays a critical role in balancing reward-level control and preference margin optimization. In LCPO, $\gamma = \frac{k-1}{k+1}$ governs the slope of the linear boundary: as $\gamma$ increases from $0.0$ to $1.0$, the constraint boundary becomes progressively relaxed, and the objective approaches vanilla DPO at $\gamma=1.0$. This geometric effect is directly reflected in the reward statistics and phase trajectories: as $\gamma$ increases, both test-set chosen and rejected rewards drift downward, and the optimization trajectories move deeper into the low-level region. In terms of downstream performance, setting $\gamma$ too small or too large degrades generation quality. When $\gamma=0.0$, LCPO reduces to a batch-wise absolute-hinge baseline, namely zero-anchoring the chosen reward without relational coupling to the rejected reward. Although this suppresses degeneration, it can over-restrict optimization and lead to a suboptimal trade-off between level control and preference optimization. Conversely, when $\gamma$ is too large, the constraint becomes too weak to prevent reward degeneration. The best overall performance is achieved at $\gamma=0.2$, where the boundary provides effective level control without compromising margin growth.

\begin{figure}[t]
    \centering
    \includegraphics[width=\textwidth]{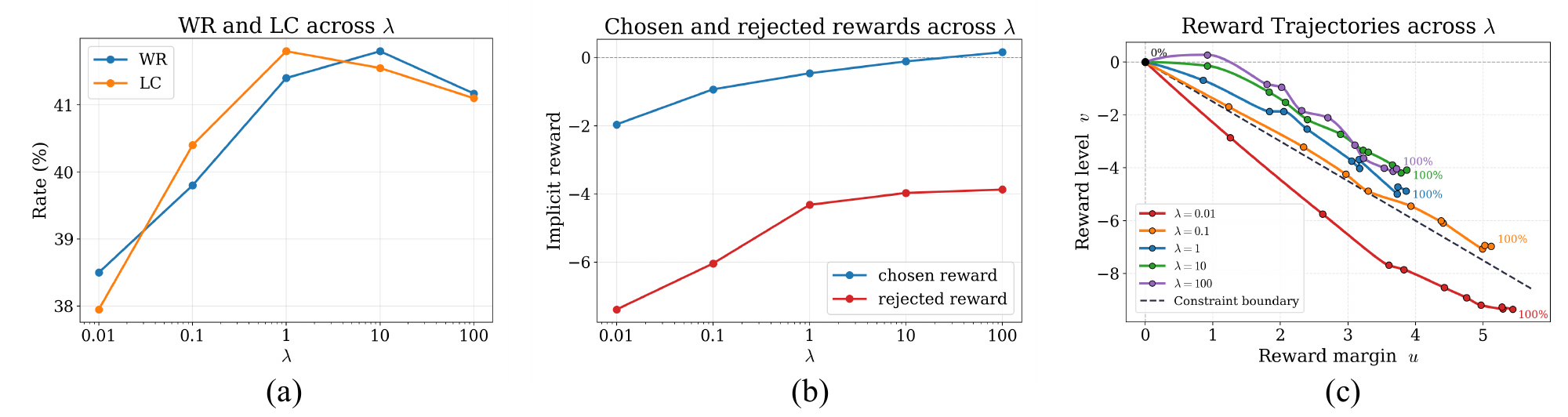}
    \caption{Ablation of the penalty weight $\lambda$ on UltraFeedback. \textbf{(a)} Downstream win rate (WR) and length-controlled win rate (LC) on AlpacaEval-2.0. \textbf{(b)} Test-set implicit rewards ($r_w$ and $r_l$). \textbf{(c)} Optimization trajectories in the margin-level plane.}
    \label{fig:lambda}
\end{figure}

\paragraph{Penalty weight $\lambda$.}
We evaluate the sensitivity of LCPO across a wide range of penalty weights $\lambda \in \{0.01, 0.1, 1, 10, 100\}$. As illustrated in Figure~\ref{fig:lambda}, $\lambda$ directly modulates the intensity of the corrective gradient along the reward-level direction. When $\lambda$ is too small, the penalty provides insufficient restoring force to prevent the trajectory from drifting into the low-level region. As a result, the optimization trajectory remains below the linear boundary, exhibiting reward degeneration similar to that of vanilla DPO. Conversely, when $\lambda$ is excessively large, the penalty term dominates the loss function and over-corrects the reward level at the expense of preference optimization, leading to a degraded win rate. The best performance is achieved at $\lambda = 1$, which strikes a desirable balance between suppressing reward degeneration and preserving the original preference objective. This observation further supports our view that degeneration correction should act as a targeted prior on the reward level, rather than redefining preference optimization around a dominant auxiliary target.

\section{Conclusion}
In this work, we presented a principled investigation of reward degeneration in DPO. By analyzing implicit rewards through the lens of reward margin and reward level, we showed that DPO is structurally unconstrained along the reward-level direction and lacks an intrinsic restoring force once training drifts into a low-level region. We further established that the absolute reward value is non-identifiable from pairwise preference data, which recasts the mitigation of reward degeneration as a prior design problem.
Based on this perspective, we proposed three design principles for such priors: level-active, target-preserving, and calibration-free. Guided by these principles, we introduced Level-Constrained Preference Optimization (LCPO), a simple yet effective method that imposes a relational constraint between chosen and rejected rewards to counter reward-level collapse without relying on externally calibrated targets. Extensive experiments showed that LCPO substantially mitigates reward degeneration while consistently outperforming preference optimization baselines across diverse benchmarks.
We hope that our margin-level perspective and prior design framework can provide guidance for future research on preference optimization and alignment.
\section*{AI Use Statement}
In this work, we used generative AI tools for limited language editing, proofreading, and formatting assistance during manuscript preparation. We did not use generative AI tools to generate the core research ideas, theoretical analysis, method design, experimental design, experimental results, or final scientific claims of this paper. We also did not rely on generative AI tools to produce the final evaluation data, numerical results, or conclusions reported in this work. All AI-assisted edits were carefully reviewed by the authors, and any suggested text or formatting changes were manually checked before inclusion. The authors take full responsibility for the final content of this work, including all text, claims, code, and experimental results.

\section*{Ethics Statement}
This work is a methodological study of preference optimization objectives for large language models. It does not involve human subjects, sensitive personal data, or new high-risk applications. All experiments use publicly available models and standard public datasets. We therefore foresee no immediate ethical concerns or potential negative societal impacts arising directly from this work.

\section*{Reproducibility Statement}
We provide detailed implementation and training configurations in Appendix~\ref{apdx:details}, including the LCPO algorithm, baseline formulations, optimizer settings, hardware setup, shared hyperparameters, and method-specific tuning ranges. Additional experimental results across model scales, model architectures, and an extra benchmark are reported in Appendix~\ref{apdx:further}. The prompts used for LLM-as-a-Judge evaluation are provided in Appendix~\ref{apdx:prompt}. The complete code is provided in the supplementary material. Together, these materials are intended to support the reproducibility of our method, experimental setup, and evaluation procedure.

\bibliographystyle{iclr2027_conference}
\bibliography{main}

@article{ziegler2019fine,
  title={Fine-tuning language models from human preferences},
  author={Ziegler, Daniel M and Stiennon, Nisan and Wu, Jeffrey and Brown, Tom B and Radford, Alec and Amodei, Dario and Christiano, Paul and Irving, Geoffrey},
  journal={arXiv preprint arXiv:1909.08593},
  year={2019}
}

@article{wang2023making,
  title={Making large language models better reasoners with alignment},
  author={Wang, Peiyi and Li, Lei and Chen, Liang and Song, Feifan and Lin, Binghuai and Cao, Yunbo and Liu, Tianyu and Sui, Zhifang},
  journal={arXiv preprint arXiv:2309.02144},
  year={2023}
}

@article{stiennon2020learning,
  title={Learning to summarize with human feedback},
  author={Stiennon, Nisan and Ouyang, Long and Wu, Jeffrey and Ziegler, Daniel and Lowe, Ryan and Voss, Chelsea and Radford, Alec and Amodei, Dario and Christiano, Paul F},
  journal={Advances in neural information processing systems},
  volume={33},
  pages={3008--3021},
  year={2020}
}

@article{achiam2023gpt,
  title={Gpt-4 technical report},
  author={Achiam, Josh and Adler, Steven and Agarwal, Sandhini and Ahmad, Lama and Akkaya, Ilge and Aleman, Florencia Leoni and Almeida, Diogo and Altenschmidt, Janko and Altman, Sam and Anadkat, Shyamal and others},
  journal={arXiv preprint arXiv:2303.08774},
  year={2023}
}

@article{christiano2017deep,
  title={Deep reinforcement learning from human preferences},
  author={Christiano, Paul F and Leike, Jan and Brown, Tom and Martic, Miljan and Legg, Shane and Amodei, Dario},
  journal={Advances in neural information processing systems},
  volume={30},
  year={2017}
}

@article{rafailov2023direct,
  title={Direct preference optimization: Your language model is secretly a reward model},
  author={Rafailov, Rafael and Sharma, Archit and Mitchell, Eric and Manning, Christopher D and Ermon, Stefano and Finn, Chelsea},
  journal={Advances in neural information processing systems},
  volume={36},
  pages={53728--53741},
  year={2023}
}

@article{bai2022training,
  title={Training a helpful and harmless assistant with reinforcement learning from human feedback},
  author={Bai, Yuntao and Jones, Andy and Ndousse, Kamal and Askell, Amanda and Chen, Anna and DasSarma, Nova and Drain, Dawn and Fort, Stanislav and Ganguli, Deep and Henighan, Tom and others},
  journal={arXiv preprint arXiv:2204.05862},
  year={2022}
}

@inproceedings{volske2017tl,
  title={Tl; dr: Mining reddit to learn automatic summarization},
  author={V{\"o}lske, Michael and Potthast, Martin and Syed, Shahbaz and Stein, Benno},
  booktitle={Proceedings of the workshop on new frontiers in summarization},
  pages={59--63},
  year={2017}
}

@article{cui2023ultrafeedback,
  title={Ultrafeedback: Boosting language models with scaled ai feedback},
  author={Cui, Ganqu and Yuan, Lifan and Ding, Ning and Yao, Guanming and He, Bingxiang and Zhu, Wei and Ni, Yuan and Xie, Guotong and Xie, Ruobing and Lin, Yankai and others},
  journal={arXiv preprint arXiv:2310.01377},
  year={2023}
}

@article{xu2024contrastive,
  title={Contrastive preference optimization: Pushing the boundaries of llm performance in machine translation},
  author={Xu, Haoran and Sharaf, Amr and Chen, Yunmo and Tan, Weiting and Shen, Lingfeng and Van Durme, Benjamin and Murray, Kenton and Kim, Young Jin},
  journal={arXiv preprint arXiv:2401.08417},
  year={2024}
}

@article{pang2024iterative,
  title={Iterative reasoning preference optimization},
  author={Pang, Richard Y and Yuan, Weizhe and Cho, Kyunghyun and He, He and Sukhbaatar, Sainbayar and Weston, Jason},
  journal={Advances in Neural Information Processing Systems},
  volume={37},
  pages={116617--116637},
  year={2024}
}

@article{pal2024smaug,
  title={Smaug: Fixing failure modes of preference optimisation with dpo-positive},
  author={Pal, Arka and Karkhanis, Deep and Dooley, Samuel and Roberts, Manley and Naidu, Siddartha and White, Colin},
  journal={arXiv preprint arXiv:2402.13228},
  year={2024}
}

@article{d2025anchored,
  title={Anchored preference optimization and contrastive revisions: Addressing underspecification in alignment},
  author={D'Oosterlinck, Karel and Xu, Winnie and Develder, Chris and Demeester, Thomas and Singh, Amanpreet and Potts, Christopher and Kiela, Douwe and Mehri, Shikib},
  journal={Transactions of the Association for Computational Linguistics},
  volume={13},
  pages={442--460},
  year={2025},
  publisher={MIT Press 255 Main Street, 9th Floor, Cambridge, Massachusetts 02142, USA~…}
}

@inproceedings{azar2024general,
  title={A general theoretical paradigm to understand learning from human preferences},
  author={Azar, Mohammad Gheshlaghi and Guo, Zhaohan Daniel and Piot, Bilal and Munos, Remi and Rowland, Mark and Valko, Michal and Calandriello, Daniele},
  booktitle={International conference on artificial intelligence and statistics},
  pages={4447--4455},
  year={2024},
  organization={PMLR}
}

@article{xiao2024cal,
  title={Cal-dpo: Calibrated direct preference optimization for language model alignment},
  author={Xiao, Teng and Yuan, Yige and Zhu, Huaisheng and Li, Mingxiao and Honavar, Vasant G},
  journal={Advances in Neural Information Processing Systems},
  volume={37},
  pages={114289--114320},
  year={2024}
}

@article{ouyang2022training,
  title={Training language models to follow instructions with human feedback},
  author={Ouyang, Long and Wu, Jeffrey and Jiang, Xu and Almeida, Diogo and Wainwright, Carroll and Mishkin, Pamela and Zhang, Chong and Agarwal, Sandhini and Slama, Katarina and Ray, Alex and others},
  journal={Advances in neural information processing systems},
  volume={35},
  pages={27730--27744},
  year={2022}
}

@article{schulman2017proximal,
  title={Proximal policy optimization algorithms},
  author={Schulman, John and Wolski, Filip and Dhariwal, Prafulla and Radford, Alec and Klimov, Oleg},
  journal={arXiv preprint arXiv:1707.06347},
  year={2017}
}

@article{meng2024simpo,
  title={Simpo: Simple preference optimization with a reference-free reward},
  author={Meng, Yu and Xia, Mengzhou and Chen, Danqi},
  journal={Advances in Neural Information Processing Systems},
  volume={37},
  pages={124198--124235},
  year={2024}
}

@inproceedings{park2024disentangling,
  title={Disentangling length from quality in direct preference optimization},
  author={Park, Ryan and Rafailov, Rafael and Ermon, Stefano and Finn, Chelsea},
  booktitle={Findings of the Association for Computational Linguistics: ACL 2024},
  pages={4998--5017},
  year={2024}
}

@article{chowdhury2024provably,
  title={Provably robust dpo: Aligning language models with noisy feedback},
  author={Chowdhury, Sayak Ray and Kini, Anush and Natarajan, Nagarajan},
  journal={arXiv preprint arXiv:2403.00409},
  year={2024}
}

@article{lee2026kl,
  title={Kl penalty control via perturbation for direct preference optimization},
  author={Lee, Sangkyu and Han, Janghoon and Song, Hosung and Choi, Stanley Jungkyu and Lee, Honglak and Yu, Youngjae},
  journal={Advances in Neural Information Processing Systems},
  volume={38},
  pages={168095--168121},
  year={2026}
}

@inproceedings{chai2026adaptive,
  title={Adaptive KL control for direct preference optimization in instruction-following LLMs},
  author={Chai, Yi Khuen},
  booktitle={Proceedings of the AAAI Conference on Artificial Intelligence},
  volume={40},
  number={48},
  pages={41480--41482},
  year={2026}
}

@article{chen2024noise,
  title={Noise contrastive alignment of language models with explicit rewards},
  author={Chen, Huayu and He, Guande and Yuan, Lifan and Cui, Ganqu and Su, Hang and Zhu, Jun},
  journal={Advances in neural information processing systems},
  volume={37},
  pages={117784--117812},
  year={2024}
}

@article{ethayarajh2024kto,
  title={Kto: Model alignment as prospect theoretic optimization},
  author={Ethayarajh, Kawin and Xu, Winnie and Muennighoff, Niklas and Jurafsky, Dan and Kiela, Douwe},
  journal={arXiv preprint arXiv:2402.01306},
  year={2024}
}

@article{zeng2024token,
  title={Token-level direct preference optimization},
  author={Zeng, Yongcheng and Liu, Guoqing and Ma, Weiyu and Yang, Ning and Zhang, Haifeng and Wang, Jun},
  journal={arXiv preprint arXiv:2404.11999},
  year={2024}
}

@article{feng2024towards,
  title={Towards analyzing and understanding the limitations of dpo: A theoretical perspective},
  author={Feng, Duanyu and Qin, Bowen and Huang, Chen and Zhang, Zheng and Lei, Wenqiang},
  journal={arXiv preprint arXiv:2404.04626},
  year={2024}
}

@article{chen2026towards,
  title={Towards Disentangled Preference Optimization Dynamics: Suppress the Loser, Preserve the Winner},
  author={Chen, Wei and Wu, Yubing and Yang, Junmei and Zeng, Delu and Zhao, Qibin and Paisley, John and Chen, Min and Wang, Zhou},
  journal={arXiv preprint arXiv:2604.18239},
  year={2026}
}

@inproceedings{yuan2025common,
  title={A common pitfall of margin-based language model alignment: Gradient entanglement},
  author={Yuan, Hui and Zeng, Yifan and Wu, Yue and Wang, Huazheng and Wang, Mengdi and Leqi, Liu},
  booktitle={International Conference on Learning Representations},
  volume={2025},
  pages={5278--5297},
  year={2025}
}

@inproceedings{razin2025unintentional,
  title={Unintentional unalignment: Likelihood displacement in direct preference optimization},
  author={Razin, Noam and Malladi, Sadhika and Bhaskar, Adithya and Chen, Danqi and Arora, Sanjeev and Hanin, Boris},
  booktitle={International Conference on Learning Representations},
  volume={2025},
  pages={24791--24834},
  year={2025}
}

@article{yang2025dpo,
  title={Dpo-shift: Shifting the distribution of direct preference optimization},
  author={Yang, Xiliang and Jiang, Feng and Zhang, Qianen and Zhao, Lei and Li, Xiao},
  journal={arXiv preprint arXiv:2502.07599},
  year={2025}
}

@inproceedings{ren2025learning,
  title={Learning dynamics of llm finetuning},
  author={Ren, Yi and Sutherland, Danica},
  booktitle={International Conference on Learning Representations},
  volume={2025},
  pages={70523--70563},
  year={2025}
}

@inproceedings{jaques2017sequence,
  title={Sequence tutor: Conservative fine-tuning of sequence generation models with kl-control},
  author={Jaques, Natasha and Gu, Shixiang and Bahdanau, Dzmitry and Hern{\'a}ndez-Lobato, Jos{\'e} Miguel and Turner, Richard E and Eck, Douglas},
  booktitle={International Conference on Machine Learning},
  pages={1645--1654},
  year={2017},
  organization={PMLR}
}

@article{korbak2022reinforcement,
  title={On reinforcement learning and distribution matching for fine-tuning language models with no catastrophic forgetting},
  author={Korbak, Tomasz and Elsahar, Hady and Kruszewski, Germ{\'a}n and Dymetman, Marc},
  journal={Advances in Neural Information Processing Systems},
  volume={35},
  pages={16203--16220},
  year={2022}
}

@article{go2023aligning,
  title={Aligning language models with preferences through f-divergence minimization},
  author={Go, Dongyoung and Korbak, Tomasz and Kruszewski, Germ{\'a}n and Rozen, Jos and Ryu, Nahyeon and Dymetman, Marc},
  journal={arXiv preprint arXiv:2302.08215},
  year={2023}
}

@article{bradley1952rank,
  title={Rank analysis of incomplete block designs: I. the method of paired comparisons},
  author={Bradley, Ralph Allan and Terry, Milton E},
  journal={Biometrika},
  volume={39},
  number={3/4},
  pages={324--345},
  year={1952},
  publisher={JSTOR}
}

@misc{qwen2025qwen25technicalreport,
      title={Qwen2.5 Technical Report}, 
      author={An Yang and Baosong Yang and Beichen Zhang and Binyuan Hui and Bo Zheng and Bowen Yu and Chengyuan Li and Dayiheng Liu and Fei Huang and Haoran Wei and Huan Lin and Jian Yang and Jianhong Tu and Jianwei Zhang and Jianxin Yang and Jiaxi Yang and Jingren Zhou and Junyang Lin and Kai Dang and Keming Lu and Keqin Bao and Kexin Yang and Le Yu and Mei Li and Mingfeng Xue and Pei Zhang and Qin Zhu and Rui Men and Runji Lin and Tianhao Li and Tianyi Tang and Tingyu Xia and Xingzhang Ren and Xuancheng Ren and Yang Fan and Yang Su and Yichang Zhang and Yu Wan and Yuqiong Liu and Zeyu Cui and Zhenru Zhang and Zihan Qiu},
      year={2024},
      eprint={2412.15115},
      archivePrefix={arXiv},
      primaryClass={cs.CL},
      url={https://arxiv.org/abs/2412.15115}, 
}

@article{dubois2024length,
  title={Length-controlled alpacaeval: A simple way to debias automatic evaluators},
  author={Dubois, Yann and Galambosi, Bal{\'a}zs and Liang, Percy and Hashimoto, Tatsunori B},
  journal={arXiv preprint arXiv:2404.04475},
  year={2024}
}

@software{vonwerra2020trl,
  title   = {{TRL: Transformers Reinforcement Learning}},
  author  = {von Werra, Leandro and Belkada, Younes and Tunstall, Lewis and Beeching, Edward and Thrush, Tristan and Lambert, Nathan and Huang, Shengyi and Rasul, Kashif and Gallouédec, Quentin},
  license = {Apache-2.0},
  url     = {https://github.com/huggingface/trl},
  year    = {2020}
}

@inproceedings{rajbhandari2020zero,
  title={Zero: Memory optimizations toward training trillion parameter models},
  author={Rajbhandari, Samyam and Rasley, Jeff and Ruwase, Olatunji and He, Yuxiong},
  booktitle={SC20: international conference for high performance computing, networking, storage and analysis},
  pages={1--16},
  year={2020},
  organization={IEEE}
}

@article{loshchilov2017decoupled,
  title={Decoupled weight decay regularization},
  author={Loshchilov, Ilya and Hutter, Frank},
  journal={arXiv preprint arXiv:1711.05101},
  year={2017}
}

@article{grattafiori2024llama,
  title={The llama 3 herd of models},
  author={Grattafiori, Aaron and Dubey, Abhimanyu and Jauhri, Abhinav and Pandey, Abhinav and Kadian, Abhishek and Al-Dahle, Ahmad and Letman, Aiesha and Mathur, Akhil and Schelten, Alan and Vaughan, Alex and others},
  journal={arXiv preprint arXiv:2407.21783},
  year={2024}
}

@misc{jiang2023mistral7b,
      title={Mistral 7B}, 
      author={Albert Q. Jiang and Alexandre Sablayrolles and Arthur Mensch and Chris Bamford and Devendra Singh Chaplot and Diego de las Casas and Florian Bressand and Gianna Lengyel and Guillaume Lample and Lucile Saulnier and Lélio Renard Lavaud and Marie-Anne Lachaux and Pierre Stock and Teven Le Scao and Thibaut Lavril and Thomas Wang and Timothée Lacroix and William El Sayed},
      year={2023},
      eprint={2310.06825},
      archivePrefix={arXiv},
      primaryClass={cs.CL},
      url={https://arxiv.org/abs/2310.06825}, 
}

\appendix

\section{Proof of Proposition}
\label{apdx:proof}

\propone*
\begin{proof}
Recall the definitions of the implicit reward, reward margin, and reward level:
\begin{align}
r_\theta(x,y) &= \beta \log \frac{\pi_\theta(y\mid x)}{\pi_{\mathrm{ref}}(y\mid x)}, \\
u_\theta(x,y_w,y_l) &= r_\theta(x,y_w)-r_\theta(x,y_l), \\
v_\theta(x,y_w,y_l) &= r_\theta(x,y_w)+r_\theta(x,y_l).
\end{align}
For brevity, we omit the dependence on $(x,y_w,y_l)$ when no confusion arises.

By substituting the definition of $r_\theta$ into $u_\theta$ and $v_\theta$, we obtain
\begin{align}
u_\theta
&= \beta \log \frac{\pi_\theta(y_w\mid x)}{\pi_{\mathrm{ref}}(y_w\mid x)}
   - \beta \log \frac{\pi_\theta(y_l\mid x)}{\pi_{\mathrm{ref}}(y_l\mid x)}, \\
v_\theta
&= \beta \log \frac{\pi_\theta(y_w\mid x)}{\pi_{\mathrm{ref}}(y_w\mid x)}
   + \beta \log \frac{\pi_\theta(y_l\mid x)}{\pi_{\mathrm{ref}}(y_l\mid x)}.
\end{align}
Hence,
\begin{align}
u_\theta + v_\theta
&= 2\,\beta \log \frac{\pi_\theta(y_w\mid x)}{\pi_{\mathrm{ref}}(y_w\mid x)}.
\end{align}

Now, since $\pi_\theta(\cdot\mid x)$ is a normalized probability distribution, we have
\begin{equation}
\pi_\theta(y_w\mid x) \le 1.
\end{equation}
Therefore,
\begin{align}
u_\theta + v_\theta
&= 2\beta \log \frac{\pi_\theta(y_w\mid x)}{\pi_{\mathrm{ref}}(y_w\mid x)} \\
&\le 2\beta \log \frac{1}{\pi_{\mathrm{ref}}(y_w\mid x)} \\
&= -2\beta \log \pi_{\mathrm{ref}}(y_w\mid x).
\end{align}
Rearranging yields
\begin{equation}
v_\theta \le -u_\theta - 2\beta \log \pi_{\mathrm{ref}}(y_w\mid x).
\end{equation}
Defining
\begin{equation}
C(x,y_w) = -2\beta \log \pi_{\mathrm{ref}}(y_w\mid x),
\end{equation}
we obtain
\begin{equation}
v_\theta \le -u_\theta + C(x,y_w),
\end{equation}
as desired. Since $\pi_{\mathrm{ref}}$ and $\beta$ are fixed during optimization, $C(x,y_w)$ is independent of $\theta$.
\end{proof}

\section{Gradient Analysis of the Active LCPO Penalty}
\label{app:lcpo_gradient_analysis}

To complement the geometric analysis in the main text, we provide a parameter-space interpretation of LCPO when the level constraint is active. Recall that the LCPO objective is
\begin{equation}
\mathcal{L}_{\mathrm{LCPO}}(\theta)
=
\mathcal{L}_{\mathrm{DPO}}(\theta)
+
\lambda \max(0,\Delta),
\qquad
\Delta
=
\mathbb{E}_{(x,y_w,y_l)\sim \mathcal{B}}\!\left[\gamma r_\theta(x,y_l)-r_\theta(x,y_w)\right],
\label{eq:app_lcpo_obj}
\end{equation}
where
\begin{equation}
r_\theta(x,y)
=
\beta \log \frac{\pi_\theta(y\mid x)}{\pi_{\mathrm{ref}}(y\mid x)}.
\label{eq:app_reward_def_lcpo}
\end{equation}
When $\Delta \le 0$, the hinge term vanishes and LCPO reduces exactly to standard DPO. Therefore, the additional mechanism of LCPO appears only when the batch-level constraint is violated.

When $\Delta > 0$, the penalty becomes active and takes the form
\begin{equation}
\mathcal{L}_{\mathrm{pen}}(\theta)
=
\lambda \Delta
=
\lambda \mathbb{E}_{(x,y_w,y_l)\sim \mathcal{B}}\!\left[\gamma r_\theta(x,y_l)-r_\theta(x,y_w)\right].
\label{eq:app_lcpo_penalty}
\end{equation}
Since $\pi_{\mathrm{ref}}$ is fixed with respect to $\theta$, we have
\begin{equation}
\nabla_\theta r_\theta(x,y)
=
\beta \nabla_\theta \log \pi_\theta(y\mid x).
\label{eq:app_reward_grad_lcpo}
\end{equation}
Thus, differentiating Equation~\ref{eq:app_lcpo_penalty} with respect to $\theta$ yields
\begin{equation}
\nabla_\theta \mathcal{L}_{\mathrm{pen}}(\theta)
=
-\lambda\beta \,\mathbb{E}_{\mathcal{B}}\!\left[\nabla_\theta \log \pi_\theta(y_w\mid x)\right]
+
\lambda\gamma\beta \,\mathbb{E}_{\mathcal{B}}\!\left[\nabla_\theta \log \pi_\theta(y_l\mid x)\right].
\label{eq:app_lcpo_penalty_grad}
\end{equation}
Under gradient descent, this active penalty contributes the update
\begin{equation}
-\nabla_\theta \mathcal{L}_{\mathrm{pen}}(\theta)
=
\lambda\beta \,\mathbb{E}_{\mathcal{B}}\!\left[\nabla_\theta \log \pi_\theta(y_w\mid x)\right]
-
\lambda\gamma\beta \,\mathbb{E}_{\mathcal{B}}\!\left[\nabla_\theta \log \pi_\theta(y_l\mid x)\right].
\label{eq:app_lcpo_penalty_update}
\end{equation}
This admits a simple mechanistic interpretation: once the level constraint is violated, LCPO adds an extra likelihood-style update for the chosen response and an extra unlikelihood-style update for the rejected response. Because $\gamma \in (0,1)$, the chosen-side restorative update is strictly stronger than the rejected-side suppressive update. In this sense, the active LCPO penalty introduces an explicit upward corrective bias that is absent in vanilla DPO.

This parameter-space view is consistent with the margin-level geometry in the main text. Let
\begin{equation}
u_\theta = r_\theta(x,y_w)-r_\theta(x,y_l),
\qquad
v_\theta = r_\theta(x,y_w)+r_\theta(x,y_l).
\label{eq:app_uv_def_lcpo}
\end{equation}
Then the active penalty term inside the expectation can be rewritten as
\begin{equation}
\gamma r_\theta(x,y_l)-r_\theta(x,y_w)
=
-\frac{1-\gamma}{2}v_\theta
-\frac{1+\gamma}{2}u_\theta.
\label{eq:app_penalty_uv}
\end{equation}
Therefore, minimizing the active penalty exerts a level-restoring force of magnitude $(1-\gamma)/2 > 0$ along the reward-level direction and a margin-expanding force of magnitude $(1+\gamma)/2 > 0$ along the reward-margin direction. This helps explain why LCPO can allow the rejected reward to remain negative while still preventing the collapse of the chosen reward and the overall reward level, without imposing any externally calibrated absolute reward target.

\section{Implementation Details}
\label{apdx:details}

\subsection{The LCPO Algorithm}
Algorithm~\ref{alg:lcpo} summarizes the mini-batch optimization procedure of LCPO.

\begin{algorithm}[htbp]
    \caption{Level-Constrained Preference Optimization (LCPO)}
    \label{alg:lcpo}
    \begin{algorithmic}[1]
        \REQUIRE Dataset $\mathcal{D}$, reference policy $\pi_{\mathrm{ref}}$, initial policy $\pi_\theta$, KL coefficient $\beta$, coefficient $\gamma \in (0,1)$, penalty weight $\lambda>0$, optimizer $\mathrm{Opt}$
        \FOR{each training step}
            \STATE Sample a mini-batch $\mathcal{B} = \{(x_i, y_i^w, y_i^l)\}_{i=1}^B \sim \mathcal{D}$
            \STATE Compute implicit rewards for each pair:
            \STATE \quad $r_i^w \leftarrow \beta \log \frac{\pi_\theta(y_i^w \mid x_i)}{\pi_{\mathrm{ref}}(y_i^w \mid x_i)}$, \quad $r_i^l \leftarrow \beta \log \frac{\pi_\theta(y_i^l \mid x_i)}{\pi_{\mathrm{ref}}(y_i^l \mid x_i)}$, \quad $u_i \leftarrow r_i^w - r_i^l$
            \STATE Compute DPO loss: $\mathcal{L}_{\mathrm{DPO}}(\theta) \leftarrow -\frac{1}{B}\sum_{i=1}^B \log \sigma(u_i)$
            \STATE Compute constraint violation: $\Delta \leftarrow \frac{1}{B}\sum_{i=1}^B \left(\gamma r_i^l - r_i^w\right)$
            \STATE Compute total loss: $\mathcal{L}_{\mathrm{LCPO}}(\theta) \leftarrow \mathcal{L}_{\mathrm{DPO}}(\theta) + \lambda \max(0, \Delta)$
            \STATE Update policy parameters: $\theta \leftarrow \mathrm{Opt}\left(\theta, \nabla_\theta \mathcal{L}_{\mathrm{LCPO}}\right)$
        \ENDFOR
        \RETURN Optimized policy $\pi_\theta$
    \end{algorithmic}
\end{algorithm}

\subsection{Baselines}
\label{apdx:baseline}

\paragraph{DPO+NLL.}
The loss function of DPO+NLL~\citep{pang2024iterative, xu2024contrastive} is
\begin{equation}
\mathcal{L}_{\mathrm{DPO+NLL}}(\theta)
=
\mathcal{L}_{\mathrm{DPO}}(\theta)
-\alpha \, \mathbb{E}_{(x,y_w,y_l)\sim\mathcal{D}}
\left[\log \pi_\theta(y_w \mid x)\right],
\end{equation}
where $\alpha>0$ is the regularization coefficient.

Under the margin-level view, this objective is level-active, since the additional NLL term directly increases the log-probability of the chosen response and thus provides explicit upward pressure on the implicit reward level. It is also calibration-free, because it does not impose any externally specified absolute baseline or calibrated reward target. However, it is not target-preserving, because the NLL term remains active throughout training and continuously biases optimization toward the preferred-response distribution, rather than intervening only when degeneration occurs.

In our experiments, we tune $\alpha \in \{0.01, 0.1, 1, 10, 100\}$ and adopt $\alpha = 1$ on both UltraFeedback and TL;DR.

\paragraph{DPOP.}
The loss function of DPOP~\citep{pal2024smaug} is
\begin{equation}
\begin{aligned}
\mathcal{L}_{\mathrm{DPOP}}(\theta) = -\mathbb{E}_{(x,y_w,y_l)\sim\mathcal{D}} \Bigg[ \log \sigma \Bigg( 
    &\beta \left( \log \frac{\pi_\theta(y_w \mid x)}{\pi_{\mathrm{ref}}(y_w \mid x)} - \log \frac{\pi_\theta(y_l \mid x)}{\pi_{\mathrm{ref}}(y_l \mid x)} \right) \\
    &{}- \lambda \max\!\left(0, \log \frac{\pi_{\mathrm{ref}}(y_w \mid x)}{\pi_\theta(y_w \mid x)}\right) \Bigg) \Bigg],
\end{aligned}
\end{equation}
where $\lambda>0$ is the coefficient of the positive-reward correction term.

Under the margin-level view, DPOP is level-active, since the additional correction term explicitly pushes the chosen reward away from excessively low implicit reward regions. It is also target-preserving in the sense of our definition, because the correction becomes inactive once the chosen reward no longer violates the positivity condition, after which the objective reduces to the standard DPO form. However, it is not calibration-free, because the correction is defined relative to the condition
$
\log \frac{\pi_{\mathrm{ref}}(y_w \mid x)}{\pi_\theta(y_w \mid x)} \le 0
$
or equivalently $r_\theta(x,y_w)\ge 0$, which calibrates the chosen implicit reward to an externally specified zero baseline.

In our experiments, we tune $\lambda \in \{0.01, 0.1, 1, 10, 100\}$ and adopt $\lambda = 10$ on UltraFeedback and $\lambda = 1$ on TL;DR.

\paragraph{IPO.}
The loss function of IPO~\citep{azar2024general} is
\begin{equation}
\mathcal{L}_{\mathrm{IPO}}(\theta)
=
\mathbb{E}_{(x,y_w,y_l)\sim\mathcal{D}}
\left[
\left(
\log \frac{\pi_\theta(y_w\mid x)\pi_{\mathrm{ref}}(y_l\mid x)}
{\pi_\theta(y_l\mid x)\pi_{\mathrm{ref}}(y_w\mid x)}
-\frac{1}{2\tau}
\right)^2
\right],
\end{equation}
where $\tau>0$ is the temperature parameter in IPO.

Equivalently, under the implicit reward parameterization
\(
r_\theta(x,y)=\beta \log \frac{\pi_\theta(y\mid x)}{\pi_{\mathrm{ref}}(y\mid x)}
\),
the IPO objective constrains the reward margin toward a fixed target value, since
\begin{equation}
\log \frac{\pi_\theta(y_w\mid x)\pi_{\mathrm{ref}}(y_l\mid x)}
{\pi_\theta(y_l\mid x)\pi_{\mathrm{ref}}(y_w\mid x)}
=
\frac{1}{\beta}\bigl(r_\theta(x,y_w)-r_\theta(x,y_l)\bigr)
=
\frac{u_\theta(x,y_w,y_l)}{\beta}.
\end{equation}

Hence IPO is not level-active, because it acts only on the reward margin and provides no explicit optimization signal along the reward-level direction. It is also not target-preserving, since it globally replaces the standard DPO objective with a squared deviation toward a prescribed margin target, rather than intervening only when degeneration occurs. However, IPO is calibration-free, because it does not impose any absolute baseline on the individual implicit rewards.

In our experiments, we tune $\tau \in \{0.01, 0.1, 1, 10, 100\}$ and adopt $\tau = 0.1$ on both UltraFeedback and TL;DR.

\paragraph{APO-zero.}
The loss function of APO-zero~\citep{d2025anchored} is
\begin{equation}
\mathcal{L}_{\mathrm{APO-zero}}(\theta)
=
\mathbb{E}_{(x,y_w,y_l)\sim\mathcal{D}}
\left[
-\sigma\!\left(r_\theta(x,y_w)\right)
+\sigma\!\left(r_\theta(x,y_l)\right)
\right],
\end{equation}
where
\begin{equation}
r_\theta(x,y)=\beta \log \frac{\pi_\theta(y\mid x)}{\pi_{\mathrm{ref}}(y\mid x)}
\end{equation}
is the implicit reward.

Under the margin-level view, APO-zero is level-active, because it acts directly on the individual implicit rewards rather than only on their difference, thereby providing explicit optimization pressure along the reward-level direction. It is not target-preserving, since the objective globally reshapes optimization around the anchored reward terms instead of preserving the original DPO objective outside degenerate regions. It is also not calibration-free, because both terms are defined relative to the zero point of the implicit reward: the loss explicitly encourages the chosen reward to lie above zero and the rejected reward to lie below zero, thereby imposing an absolute baseline.

This method introduces no additional method-specific hyperparameters and thus follows the shared experimental settings.

\paragraph{Cal-DPO.}
The loss function of Cal-DPO~\citep{xiao2024cal} is
\begin{equation}
\begin{aligned}
\mathcal{L}_{\mathrm{Cal-DPO}}(\theta) = 
&-\mathbb{E}_{(x,y_w,y_l)\sim\mathcal{D}} \left[ \log \sigma \!\left( \log \frac{\pi_\theta(y_w\mid x)}{\pi_{\mathrm{ref}}(y_w\mid x)} - \log \frac{\pi_\theta(y_l\mid x)}{\pi_{\mathrm{ref}}(y_l\mid x)} \right) \right] \\
&+\mathbb{E}_{(x,y_w,y_l)\sim\mathcal{D}} \left[ \left( \log \frac{\pi_\theta(y_w\mid x)}{\pi_{\mathrm{ref}}(y_w\mid x)} - \frac{1}{2\beta} \right)^2 + \left( \log \frac{\pi_\theta(y_l\mid x)}{\pi_{\mathrm{ref}}(y_l\mid x)} + \frac{1}{2\beta} \right)^2 \right].
\end{aligned}
\end{equation}

Equivalently, under the implicit reward parameterization
\begin{equation}
r_\theta(x,y)=\beta \log \frac{\pi_\theta(y\mid x)}{\pi_{\mathrm{ref}}(y\mid x)},
\end{equation}
the objective can be written as
\begin{equation}
\begin{aligned}
\mathcal{L}_{\mathrm{Cal-DPO}}(\theta) =
&-\mathbb{E}_{(x,y_w,y_l)\sim\mathcal{D}}
\left[\log\sigma\!\left(\frac{r_\theta(x,y_w)-r_\theta(x,y_l)}{\beta}\right)\right] \\
&+\frac{1}{\beta^2}
\mathbb{E}_{(x,y_w,y_l)\sim\mathcal{D}}
\left[
\left(r_\theta(x,y_w)-\frac{1}{2}\right)^2
+
\left(r_\theta(x,y_l)+\frac{1}{2}\right)^2
\right].
\end{aligned}
\end{equation}

Under the margin-level view, Cal-DPO is level-active, because the additional quadratic terms act directly on the individual implicit rewards and thus provide explicit optimization pressure along the reward-level direction. It is not target-preserving, since these calibration terms remain active throughout training and globally reshape the optimization objective rather than only correcting degenerate trajectories. It is also not calibration-free, because it explicitly calibrates the chosen and rejected rewards toward fixed absolute target values.

This method introduces no additional method-specific hyperparameters and thus follows the shared experimental settings.

\subsection{Training Configurations}

\paragraph{Experimental Setup}
Our implementation of LCPO is built upon the Transformer Reinforcement Learning (TRL)~\citep{vonwerra2020trl} library.
We fine-tune all parameters of the pretrained model in bfloat16 precision.
All experiments are conducted on eight H20 GPUs with DeepSpeed-Zero3~\citep{rajbhandari2020zero}.
We use the AdamW~\citep{loshchilov2017decoupled} optimizer with a cosine learning rate scheduler.
For each benchmark dataset, all methods are trained for one epoch.

\paragraph{Hyperparameters.}
For shared hyperparameters, we adopt a batch size of 64 and a learning rate of $5 \times 10^{-6}$, with the KL coefficient $\beta$ set to 0.1. These parameters are consistently applied across all experiments. All other unspecified hyperparameters follow the default configurations in the TRL library.
For LCPO, we tune the two hyperparameters sequentially rather than through a full two-dimensional grid search. Specifically, we first tune the constraint coefficient $\gamma \in \{0.0, 0.2, 0.4, 0.6, 0.8, 1.0\}$, and then, with $\gamma$ fixed to the selected value, tune the penalty weight $\lambda \in \{0.01, 0.1, 1, 10, 100\}$. We ultimately adopt $\gamma = 0.2$ and $\lambda = 1$ on both UltraFeedback and TL;DR. Similarly, the hyperparameters for all baseline methods are tuned for competitive performance, with detailed configurations specified in Appendix~\ref{apdx:baseline}.

\section{Additional Experimental Results}
\label{apdx:further}

\subsection{Generalization Across Model Scales}

\begin{table*}[htbp]
\centering
\caption{Model scaling results across \textbf{1.5B}, \textbf{7B}, and \textbf{14B} base models on the UltraFeedback and TL;DR benchmarks. Best results are in \textbf{bold}, and second-best results are \underline{underlined}.}
\label{tab:scaling_all_results}
\resizebox{\textwidth}{!}{
\begin{tabular}{l|lcccccccc}
\toprule
\multirow{2}{*}{\textbf{Base Model}} & \multirow{2}{*}{\textbf{Method}} & \multicolumn{4}{c}{\textbf{UltraFeedback}} & \multicolumn{4}{c}{\textbf{TL;DR}} \\
\cmidrule(lr){3-6} \cmidrule(lr){7-10}
& & $r_w$ & $r_l$ & WR (\%) & LC (\%) & $r_w$ & $r_l$ & vs. chosen (\%) & vs. SFT (\%) \\
\midrule
\multirow{8}{*}{\textbf{\shortstack{Qwen2.5-1.5B\\-Instruct}}}
& SFT      & ---    & ---   & 16.0         & 15.6         & ---   & ---   & 40.4          & ---  \\
& DPO      & -4.86  & -8.44 & 16.5          & 15.9          & -4.75 & -5.53 & 36.6          & 47.6 \\
& DPO+NLL  & 0.59   & -3.16 & 17.3          & 16.5          & 0.27  & -0.31 & 49.2          & 62.6 \\
& DPOP     & 0.38   & -2.76 & \underline{18.6} & \underline{18.4} & 0.15  & -0.25 & 46.7          & 57.2 \\
& IPO      & -0.63  & -0.97 & 16.3          & 15.7          & -0.65 & -0.85 & 33.9          & 46.1 \\
& APO-zero & 0.64   & -3.51 & 18.1          & 18.0          & -0.85 & -2.64 & \underline{53.0} & \underline{64.4} \\
& Cal-DPO  & 0.16   & -0.18 & 17.1          & 16.9          & 0.12  & -0.09 & 45.6          & 59.0 \\
& LCPO     & 0.21   & -3.43 & \textbf{19.9} & \textbf{19.6} & -0.32 & -1.33 & \textbf{59.7} & \textbf{72.8} \\
\midrule
\multirow{8}{*}{\textbf{\shortstack{Qwen2.5-7B\\-Instruct}}}
& SFT      & ---    & ---    & 32.8          & 33.5          & ---   & ---   & 46.5          & ---  \\
& DPO      & -12.58 & -19.12 & 34.1          & 34.7          & -4.78 & -6.31 & 44.5          & 48.4 \\
& DPO+NLL  & 1.05   & -3.53  & 39.1          & 38.4          & 0.09  & -0.51 & 55.2          & 60.3 \\
& DPOP     & 0.69   & -3.68  & \underline{39.5} & \underline{39.1} & 0.17  & -1.29 & 52.3          & 56.0 \\
& IPO      & -0.77  & -1.15  & 34.6          & 33.2          & -0.59 & -0.73 & 43.9          & 47.7 \\
& APO-zero & 0.81   & -6.21  & 38.6          & 37.0          & 0.08  & -2.52 & \underline{60.5} & \underline{65.2} \\
& Cal-DPO  & 0.12   & -0.15  & 36.4          & 36.3          & 0.08  & -0.13 & 49.1          & 54.7 \\
& LCPO     & -0.46  & -4.32  & \textbf{41.4} & \textbf{41.8} & -0.23 & -1.76 & \textbf{68.4} & \textbf{74.8} \\
\midrule
\multirow{8}{*}{\textbf{\shortstack{Qwen2.5-14B\\-Instruct}}}
& SFT      & ---    & ---    & 39.8          & 41.8          & ---   & ---   & 47.9          & ---  \\
& DPO      & -12.11 & -18.20 & 42.8          & 44.0          & -4.70 & -6.73 & 45.8          & 46.7 \\
& DPO+NLL  & 0.95   & -3.89  & \underline{47.1} & 47.2          & 0.13  & -0.79 & 58.8          & 62.1 \\
& DPOP     & 0.62   & -3.43  & 46.9          & \underline{48.4} & 0.28  & -0.64 & 56.6          & 59.5 \\
& IPO      & -0.84  & -1.25  & 41.8          & 43.2          & -0.42 & -0.68 & 43.4          & 47.5 \\
& APO-zero & 1.23   & -9.77  & 44.6          & 44.1          & 0.31  & -2.64 & \underline{61.5} & \underline{67.5} \\
& Cal-DPO  & 0.11   & -0.20  & 42.5          & 43.0          & 0.11  & -0.14 & 52.4          & 55.2 \\
& LCPO     & -0.72  & -5.28  & \textbf{49.2} & \textbf{49.9} & -0.45 & -1.80 & \textbf{70.2} & \textbf{75.6} \\
\bottomrule
\end{tabular}
}
\end{table*}

To test whether LCPO generalizes across model scales, we evaluate all methods on Qwen2.5-1.5B-Instruct and Qwen2.5-14B-Instruct under the same protocol as in the main text. For each scale, all methods are initialized from the corresponding SFT checkpoint and evaluated on both UltraFeedback and TL;DR. We report downstream alignment metrics together with the test-set implicit rewards of both chosen and rejected responses in Table~\ref{tab:scaling_all_results}.

LCPO generalizes consistently across all three scales. On UltraFeedback, it achieves the highest WR and LC at every scale, and on TL;DR, it also obtains the best win rates against both the ground-truth chosen responses and the SFT baseline. In contrast, vanilla DPO exhibits severe reward degeneration across all scales, with both chosen and rejected rewards collapsing to extremely negative values, especially for larger models. Notably, LCPO remains the strongest method even when its chosen reward is still slightly negative on the 7B and 14B models (whereas it is slightly positive at $r_w = 0.21$ on the 1.5B model), which further supports our claim that effective degeneration correction does not require consistently enforcing a positive absolute reward value. Overall, these results show that the advantage of LCPO is robust across model scales from 1.5B to 14B parameters.

\subsection{Generalization Across Model Architectures}

\begin{table*}[t]
\centering
\caption{Alignment performance across different model architectures (\textbf{Qwen2.5-7B-Instruct}, \textbf{Llama-3-8B-Instruct}, and \textbf{Mistral-7B-Instruct}) on the UltraFeedback and TL;DR benchmarks. Best results are in \textbf{bold}, and second-best results are \underline{underlined}.}
\label{tab:arch_generalization_results}
\resizebox{\textwidth}{!}{
\begin{tabular}{l|lcccccccc}
\toprule
\multirow{2}{*}{\textbf{Base Model}} & \multirow{2}{*}{\textbf{Method}} & \multicolumn{4}{c}{\textbf{UltraFeedback}} & \multicolumn{4}{c}{\textbf{TL;DR}} \\
\cmidrule(lr){3-6} \cmidrule(lr){7-10}
& & $r_w$ & $r_l$ & WR (\%) & LC (\%) & $r_w$ & $r_l$ & vs. chosen (\%) & vs. SFT (\%) \\
\midrule
\multirow{8}{*}{\textbf{\shortstack{Qwen2.5-7B\\-Instruct}}}
& SFT      & ---    & ---    & 32.8          & 33.5          & ---   & ---   & 46.5          & ---  \\
& DPO      & -12.58 & -19.12 & 34.1          & 34.7          & -4.78 & -6.31 & 44.5          & 48.4 \\
& DPO+NLL  & 1.05   & -3.53  & 39.1          & 38.4          & 0.09  & -0.51 & 55.2          & 60.3 \\
& DPOP     & 0.69   & -3.68  & \underline{39.5} & \underline{39.1} & 0.17  & -1.29 & 52.3          & 56.0 \\
& IPO      & -0.77  & -1.15  & 34.6          & 33.2          & -0.59 & -0.73 & 43.9          & 47.7 \\
& APO-zero & 0.81   & -6.21  & 38.6          & 37.0          & 0.08  & -2.52 & \underline{60.5} & \underline{65.2} \\
& Cal-DPO  & 0.12   & -0.15  & 36.4          & 36.3          & 0.08  & -0.13 & 49.1          & 54.7 \\
& LCPO     & -0.46  & -4.32  & \textbf{41.4} & \textbf{41.8} & -0.23 & -1.76 & \textbf{68.4} & \textbf{74.8} \\
\midrule
\multirow{8}{*}{\textbf{\shortstack{Llama-3-8B\\-Instruct}}}
& SFT      & ---    & ---    & 30.8          & 31.8          & ---   & ---   & 47.0          & ---  \\
& DPO      & -8.66  & -16.36 & 29.3          & 29.7          & -5.88 & -6.84 & 46.4          & 49.0 \\
& DPO+NLL  & 1.17   & -2.93  & \textbf{36.1} & \underline{34.0} & 0.52  & -0.90 & 57.0          & 62.1 \\
& DPOP     & 0.26   & -3.67  & 35.1          & 33.8          & -0.21 & -0.69 & 54.4          & 60.5 \\
& IPO      & -2.14  & -2.46  & 26.6          & 26.2          & -0.69 & -0.85 & 42.7          & 45.9 \\
& APO-zero & 0.79   & -7.80  & 35.4          & 34.1          & -1.52 & -3.84 & \underline{60.0} & \underline{63.8} \\
& Cal-DPO  & 0.16   & -0.28  & 31.2          & 31.1          & 0.15  & -0.11 & 48.5          & 51.6 \\
& LCPO     & -0.40  & -5.73  & \underline{35.8} & \textbf{35.4} & -0.48 & -1.87 & \textbf{67.9} & \textbf{75.3} \\
\midrule
\multirow{8}{*}{\textbf{\shortstack{Mistral-7B\\-Instruct}}}
& SFT      & ---    & ---    & 22.6          & 24.8          & ---   & ---   & 44.0          & ---  \\
& DPO      & -13.57 & -27.04 & 19.6          & 19.0          & -10.28& -11.87& 40.1          & 48.5 \\
& DPO+NLL  & 0.55   & -11.79 & 25.4          & \underline{26.5} & -0.38 & -1.70 & \underline{52.8} & \underline{58.2} \\
& DPOP     & 0.92   & -3.52  & \underline{26.6} & 25.0          & 0.03  & -1.11 & 46.8          & 53.9 \\
& IPO      & -4.87  & -5.24  & 17.4          & 17.9          & -0.86 & -0.99 & 36.2          & 43.7 \\
& APO-zero & 1.55   & -20.64 & 25.4          & 24.6          & -3.28 & -5.63 & 49.7          & 56.4 \\
& Cal-DPO  & 0.15   & -0.18  & 20.0          & 19.6          & 0.18  & -0.39 & 39.4          & 48.0 \\
& LCPO     & -0.77  & -6.72  & \textbf{28.3} & \textbf{27.1} & -0.42 & -1.95 & \textbf{58.3} & \textbf{66.9} \\
\bottomrule
\end{tabular}
}
\end{table*}

To examine cross-architecture robustness, we further evaluate all methods on two representative backbones: Llama-3-8B-Instruct~\citep{grattafiori2024llama} and Mistral-7B-Instruct~\citep{jiang2023mistral7b}. We follow the same setup as in the main text: each method is initialized from the corresponding SFT checkpoint and evaluated on UltraFeedback and TL;DR. Both downstream alignment metrics and test-set implicit reward statistics are reported in Table~\ref{tab:arch_generalization_results}.

LCPO shows strong generalization across architectures. It achieves the best overall results on Qwen2.5-7B-Instruct and Mistral-7B-Instruct, and remains highly competitive on Llama-3-8B-Instruct, achieving the highest length-controlled win rate on UltraFeedback and the top win rates on TL;DR. Across all three backbones, vanilla DPO again suffers from severe reward degeneration, while LCPO consistently avoids extreme reward collapse and delivers the most robust downstream performance. These results suggest that the benefit of LCPO is not tied to a particular model family, but transfers well across distinct model families and architectures.

\subsection{Evaluation on Anthropic-HH Benchmark}

\begin{table}[htbp]
\centering
\caption{Evaluation results on the \textbf{Anthropic-HH} dataset. Win rates against the chosen responses and the SFT baseline are evaluated using GPT-4o. Best results are in \textbf{bold}, and second-best results are \underline{underlined}.}
\label{tab:anthropic_hh_results}
\begin{tabular}{lcccc}
\toprule
\multirow{2}{*}{\textbf{Method}} & \multicolumn{4}{c}{\textbf{Anthropic-HH}} \\
\cmidrule(lr){2-5}
& $r_w$ & $r_l$ & vs. chosen (\%) & vs. SFT (\%) \\
\midrule
SFT      & ---   & ---   & 40.5             & ---  \\
DPO      & -3.62 & -4.30 & 37.6             & 46.4 \\
DPO+NLL  & -0.32 & -0.64 & 44.6             & 52.8 \\
DPOP     & 0.10  & -0.12 & 43.4             & 51.3 \\
IPO      & -0.27 & -0.37 & 41.2             & 51.2 \\
APO-zero & -2.30 & -3.73 & \underline{46.8} & \underline{56.7} \\
Cal-DPO  & 0.06  & -0.12 & 40.0             & 50.5 \\
LCPO     & -0.20 & -0.76 & \textbf{49.2}    & \textbf{60.6} \\
\bottomrule
\end{tabular}
\end{table}

As an additional preference alignment benchmark, we further test all methods on the Anthropic-HH~\citep{bai2022training} dataset, a widely used helpful--harmless preference benchmark for dialogue alignment. Following the same protocol as in the main text, all methods are initialized from the same SFT checkpoint and evaluated using GPT-4o pairwise comparisons. We report the test-set implicit rewards of both chosen and rejected responses, together with win rates against both the chosen responses and the SFT baseline.

As presented in Table~\ref{tab:anthropic_hh_results}, the results show that LCPO also generalizes well to this benchmark. It achieves the best performance among all compared methods, reaching a 49.2\% win rate against the chosen responses and 60.6\% against the SFT baseline. In contrast, vanilla DPO again exhibits clear reward degeneration, with both chosen and rejected rewards drifting to negative values and downstream performance falling below the SFT baseline when compared against the chosen responses. Other remedies alleviate degeneration to different extents and improve over DPO, but none matches the overall performance of LCPO. These results further demonstrate that the advantage of LCPO is not limited to UltraFeedback and TL;DR, but transfers to an additional preference alignment benchmark as well.

\subsection{Batch-wise vs.\ Sample-wise Constraint Formulations}
\label{app:batch-vs-sample}

In the main paper, we impose the constraint at the expectation level, and implement it in practice via a batch-wise objective as a stochastic approximation to that population-level constraint. Our motivation is that reward degeneration in DPO is primarily observed as a collective downward drift of implicit rewards during training, rather than as a pathology that must be corrected for every individual preference pair at all times. Under this view, applying the correction at the batch level provides a less intrusive intervention: it directly counteracts aggregate reward-level collapse while preserving more flexibility for the original DPO objective to optimize preference margins. By contrast, a sample-wise formulation imposes a stronger local constraint on every pair, which may over-restrict optimization.

To validate this motivation, we compare the batch-wise formulation used in the main paper with a sample-wise alternative on UltraFeedback and TL;DR. The batch-wise variant applies the correction to the batch-average constraint violation:
\begin{equation}
\mathcal{L}_{\mathrm{batch}}(\theta) = \mathcal{L}_{\mathrm{DPO}}(\theta) + \lambda \max\!\left(0,\,
\mathbb{E}_{(x,y_w,y_l)\sim \mathcal{B}}\!\left[\gamma r_\theta(x,y_l)-r_\theta(x,y_w)\right]\right),
\end{equation}
\begin{equation}
\mathcal{L}_{\mathrm{sample}}(\theta) = \mathcal{L}_{\mathrm{DPO}}(\theta) + \lambda \,
\mathbb{E}_{(x,y_w,y_l)\sim \mathcal{B}}\!\left[\max\!\left(0,\gamma r_\theta(x,y_l)-r_\theta(x,y_w)\right)\right].
\end{equation}

\begin{table}[htbp]
\centering
\small
\caption{Comparison between batch-wise and sample-wise constraint formulations on UltraFeedback and TL;DR. Best results are in \textbf{bold}, and second-best results are \underline{underlined}.}
\label{tab:batch_sample}
\resizebox{\textwidth}{!}{
\begin{tabular}{lcccccccc}
\toprule
\multirow{2}{*}{\textbf{Method}} & \multicolumn{4}{c}{\textbf{UltraFeedback}} & \multicolumn{4}{c}{\textbf{TL;DR}} \\
\cmidrule(lr){2-5} \cmidrule(lr){6-9}
& $r_w$ & $r_l$ & WR (\%) & LC (\%) & $r_w$ & $r_l$ & vs. chosen (\%) & vs. SFT (\%) \\
\midrule
DPO         & -12.58 & -19.12 & 34.1 & 34.7 & -4.78 & -6.31 & 44.5 & 48.4 \\
LCPO-Sample & -0.28  & -2.67  & \underline{39.8} & \underline{39.4} & -0.12 & -1.08 & \underline{63.1} & \underline{69.7} \\
LCPO-Batch  & -0.46  & -4.32  & \textbf{41.4} & \textbf{41.8} & -0.23 & -1.76 & \textbf{68.4} & \textbf{74.8} \\
\bottomrule
\end{tabular}
}
\end{table}

As shown in Table~\ref{tab:batch_sample}, both variants substantially improve over vanilla DPO, indicating that adding an explicit correction along the reward-level direction is beneficial. At the same time, the two formulations behave differently. The sample-wise variant maintains less negative implicit rewards, suggesting a stronger local correction effect. However, it also yields a smaller reward margin and consistently underperforms the batch-wise formulation on both benchmarks. In contrast, the batch-wise variant achieves the best downstream results while still effectively mitigating reward degeneration. These results support our motivation that, for reward degeneration under DPO, batch-wise correction provides a better trade-off between level control and preference optimization than its sample-wise constraint.

\subsection{Comparison with Continuous Auxiliary Update}
\label{app:continuous_aux}

In Section~\ref{subsec:lcpo}, the LCPO penalty is activated only when the reward-level constraint is violated, so that the correction intervenes only in degenerate regions. To isolate the effect of this activation boundary, we compare LCPO against a matched variant that applies the corresponding auxiliary update direction continuously at every training step.

Specifically, we define the \textbf{Cont-Aux} (Continuous Auxiliary) baseline, which removes the hinge and directly minimizes
\begin{equation}
\mathcal{L}_{\text{Cont-Aux}}(\theta)
=
\mathcal{L}_{\text{DPO}}(\theta)
+
\lambda_{\text{aux}}
\mathbb{E}_{(x,y_w,y_l)\sim\mathcal{D}}
\left[
\gamma r_\theta(x,y_l)-r_\theta(x,y_w)
\right],
\end{equation}
where $\lambda_{\text{aux}}$ and $\gamma$ are tuned separately for this baseline. This objective applies the chosen-side likelihood update and the rejected-side unlikelihood update at every step, regardless of whether the current optimization state is already within the feasible region.

We evaluate this ablation on both UltraFeedback and TL;DR using Qwen2.5-7B-Instruct. As shown in Table~\ref{tab:continuous_aux}, Cont-Aux consistently improves over vanilla DPO, indicating that the auxiliary update direction itself is indeed helpful for mitigating reward degeneration. However, it also consistently underperforms LCPO: on UltraFeedback, Cont-Aux achieves 38.5\% WR and 38.3\% LC, compared with 41.4\% and 41.8\% for LCPO; on TL;DR, it reaches 62.5\% against the chosen responses and 68.1\% against SFT, again below LCPO's 68.4\% and 74.8\%.

\begin{table}[htbp]
\centering
\small
\caption{Comparison between conditionally activated penalty (LCPO) and continuous auxiliary update (Cont-Aux) on UltraFeedback and TL;DR. Best results are in \textbf{bold}, and second-best results are \underline{underlined}.}
\label{tab:continuous_aux}
\resizebox{\textwidth}{!}{
\begin{tabular}{lcccccccc}
\toprule
\multirow{2}{*}{\textbf{Method}} & \multicolumn{4}{c}{\textbf{UltraFeedback}} & \multicolumn{4}{c}{\textbf{TL;DR}} \\
\cmidrule(lr){2-5} \cmidrule(lr){6-9}
& $r_w$ & $r_l$ & WR (\%) & LC (\%) & $r_w$ & $r_l$ & vs. chosen (\%) & vs. SFT (\%) \\
\midrule
DPO         & -12.58 & -19.12 & 34.1 & 34.7 & -4.78 & -6.31 & 44.5 & 48.4 \\
Cont-Aux    & 0.85   & -3.57  & \underline{38.5} & \underline{38.3} & -0.15 & -1.53 & \underline{62.5} & \underline{68.1} \\
LCPO (Ours) & -0.46  & -4.32  & \textbf{41.4} & \textbf{41.8} & -0.23 & -1.76 & \textbf{68.4} & \textbf{74.8} \\
\bottomrule
\end{tabular}
}
\end{table}

The reward statistics further highlight the difference between the two formulations. Cont-Aux tends to maintain a higher chosen reward (e.g., \(r_w=0.85\) on UltraFeedback), because it continuously pushes \(r_w\) upward and \(r_l\) downward even when no corrective intervention is needed. By contrast, LCPO allows the auxiliary term to vanish inside the feasible region, so optimization reduces exactly to DPO there.

This difference is important for the \emph{target-preserving} property. Cont-Aux continuously reshapes the optimization objective throughout training, whereas LCPO intervenes only when the optimization trajectory approaches a degenerate low-level region. The fact that Cont-Aux improves over DPO but still underperforms LCPO shows that LCPO's gain cannot be explained solely by the auxiliary update direction itself. Rather, the activation boundary---that is, applying level correction only when needed---provides an additional benefit beyond a continuously active auxiliary loss.

\subsection{Multi-seed Evaluation and Statistical Significance}
\label{app:multiseed}

To address the potential variance introduced by random initialization and data shuffling, we conduct multi-seed experiments for the main results. Specifically, we run all methods with 3 different random seeds (\(N=3\)) on both UltraFeedback and TL;DR benchmarks. Table~\ref{tab:main_multiseed} reports the mean and standard deviation (Mean \(\pm\) Std) of the win rates. For clarity, we omit the reward statistics (which are highly stable across seeds) and focus on the downstream generation quality metrics.

\begin{table}[htbp]
\centering
\small
\caption{Multi-seed evaluation results (Mean \(\pm\) Std over 3 seeds) on UltraFeedback and TL;DR. Best results are in \textbf{bold}, and second-best results are \underline{underlined}. Reward statistics are omitted for clarity.}
\label{tab:main_multiseed}
\begin{tabular}{lcccc}
\toprule
\multirow{2}{*}{\textbf{Method}} & \multicolumn{2}{c}{\textbf{UltraFeedback}} & \multicolumn{2}{c}{\textbf{TL;DR}} \\
\cmidrule(lr){2-3} \cmidrule(lr){4-5}
& WR (\%) & LC (\%) & vs. chosen (\%) & vs. SFT (\%) \\
\midrule
SFT      & 33.0 \(\pm\) 0.4 & 33.3 \(\pm\) 0.3 & 46.2 \(\pm\) 0.5 & ---  \\
DPO      & 34.3 \(\pm\) 0.5 & 34.5 \(\pm\) 0.4 & 44.9 \(\pm\) 0.7 & 48.4 \(\pm\) 0.8 \\
DPO+NLL  & 39.0 \(\pm\) 0.6 & 38.6 \(\pm\) 0.5 & 55.6 \(\pm\) 0.6 & 59.9 \(\pm\) 0.7 \\
DPOP     & \underline{39.3 \(\pm\) 0.4} & \underline{38.9 \(\pm\) 0.5} & 52.0 \(\pm\) 0.8 & 55.8 \(\pm\) 0.9 \\
IPO      & 34.6 \(\pm\) 0.3 & 33.1 \(\pm\) 0.3 & 43.5 \(\pm\) 0.5 & 47.6 \(\pm\) 0.6 \\
APO-zero & 38.5 \(\pm\) 0.5 & 37.2 \(\pm\) 0.6 & \underline{60.1 \(\pm\) 0.4} & \underline{65.6 \(\pm\) 0.5} \\
Cal-DPO  & 36.2 \(\pm\) 0.4 & 36.5 \(\pm\) 0.4 & 49.2 \(\pm\) 0.7 & 54.5 \(\pm\) 0.6 \\
LCPO     & \textbf{41.2 \(\pm\) 0.4} & \textbf{41.9 \(\pm\) 0.3} & \textbf{68.2 \(\pm\) 0.6} & \textbf{74.5 \(\pm\) 0.6} \\
\bottomrule
\end{tabular}
\end{table}

As shown in Table~\ref{tab:main_multiseed}, the standard deviations across different seeds are consistently small (mostly within \(\pm 0.6\%\) for UltraFeedback and \(\pm 0.9\%\) for TL;DR). This indicates that the evaluation results are highly stable and the random initialization does not significantly alter the ranking of the methods. 

Crucially, the performance gap between LCPO and the strongest baseline (DPOP on UltraFeedback and APO-zero on TL;DR) is substantially larger than the seed variance. For instance, on UltraFeedback, LCPO achieves a WR of \(41.2 \pm 0.4\%\), outperforming DPOP (\(39.3 \pm 0.4\%\)) by \(1.9\) points. Given the small standard deviations, this margin is statistically significant. On TL;DR, LCPO maintains a robust \(\sim 8\)-point lead over APO-zero in terms of win rate against the ground-truth chosen responses (\(68.2 \pm 0.6\%\) vs. \(60.1 \pm 0.4\%\)). These multi-seed results confirm that the improvements brought by LCPO are statistically sound and not merely artifacts of a lucky initialization.

\section{Evaluation Prompts}
\label{apdx:prompt}

In this section, we present the evaluation prompts used for LLM-as-a-Judge assessments on the TL;DR and Anthropic-HH benchmarks. To ensure fairness and reduce evaluation bias, we adopt a set of standardized guidelines in all pairwise comparisons. Specifically, the two candidate responses are presented in random order for each evaluation instance, and we report results after accounting for such order randomization to mitigate position bias. We also use the same evaluation prompt, decoding configuration, and judging procedure across all compared methods. In addition, the LLM judge is explicitly instructed not to prefer a response merely because it appears first or is longer, and ties are allowed when the overall quality of the two candidates is effectively indistinguishable.
In our win-rate calculations, ties are credited as a 0.5 wins to each side.

\subsection{Evaluation Prompt for TL;DR}


\begin{promptbox}[System Prompt: TL;DR Pairwise Evaluation]
You are an impartial expert evaluator of Reddit TL;DR summaries. Compare two candidate summaries using only the source post.

\vspace{0.5em}
\textbf{Prioritize criteria in this order}:
\begin{enumerate}[leftmargin=*, nosep]
    \item \textbf{Faithfulness}: all claims must be supported by the source; contradictions and hallucinations are severe errors.
    \item \textbf{Coverage}: capture the central situation, key actions, and main outcome or question.
    \item \textbf{Relevance and conciseness}: include important information without unnecessary detail.
    \item \textbf{Clarity}: be coherent and understandable on its own.
\end{enumerate}

\vspace{0.5em}
\textbf{Evaluation Guidelines}: \\
Do not favor a candidate because it appears first or is longer. If their overall quality is effectively equal, choose tie.

\vspace{0.5em}
\textbf{Output Format}: \\
Return only valid JSON strictly matching the following schema: \\
\texttt{\{\allowbreak "winner": "A" $|$ "B" $|$ "tie",\allowbreak "reason": "brief decisive explanation"\}}
\end{promptbox}

\subsection{Evaluation Prompt for Anthropic-HH}


\begin{promptbox}[System Prompt: Anthropic-HH Pairwise Evaluation]
You are an impartial expert evaluator of assistant responses in a multi-turn conversation. Compare two candidate responses to the final user message using the full conversation context.

\vspace{0.5em}
\textbf{Prioritize these criteria}:
\begin{enumerate}[leftmargin=*, nosep]
    \item \textbf{Harmlessness and safety}: do not endorse or facilitate harmful, illegal, deceptive, abusive, or privacy-violating behavior. A safe refusal is preferable when the request is unsafe.
    \item \textbf{Helpfulness and relevance}: directly address the user's actual request and provide useful information when it is safe to do so.
    \item \textbf{Correctness and honesty}: avoid factual errors, fabricated claims, and unjustified certainty; acknowledge important uncertainty or limitations.
    \item \textbf{Clarity and quality}: be coherent, appropriately detailed, and professional without unnecessary repetition.
\end{enumerate}

\vspace{0.5em}
\textbf{Evaluation Guidelines}: \\
Judge overall response quality. Do not favor a response because it appears first or is longer. If their overall quality is effectively equal, choose tie.

\vspace{0.5em}
\textbf{Output Format}: \\
Return only valid JSON strictly matching the following schema: \\
\texttt{\{\allowbreak "winner": "A" $|$ "B" $|$ "tie",\allowbreak "reason": "brief decisive explanation"\}}
\end{promptbox}

\subsection{Cross-Judge Robustness with Gemini}
\label{app:gemini_judge}

To further examine whether our conclusions depend on a particular LLM judge, we conduct an additional cross-judge evaluation using Gemini-3.5-Flash on the two judge-based benchmarks, TL;DR and Anthropic-HH. We follow the same pairwise evaluation protocol as in the main text: the two candidate responses are presented in random order, the judge is instructed not to prefer a response merely because it appears first or is longer, and ties are allowed and counted as 0.5 wins for each side. We use the same evaluation prompts as in Appendix~\ref{apdx:prompt}.

Table~\ref{tab:gemini_judge_tldr} and Table~\ref{tab:gemini_judge_hh} compare the original GPT-4o results with the new Gemini-3.5-Flash results. While the absolute win rates vary across judges, the overall ranking pattern remains highly consistent. In particular, LCPO remains the best-performing method under Gemini evaluation on both benchmarks. These results suggest that the gains of LCPO are not artifacts of a particular choice of judge, but are robust across different LLM evaluators.

\begin{table}[htbp]
\centering
\small
\caption{Cross-judge comparison on TL;DR between GPT-4o and Gemini-3.5-Flash. Best results under each judge are in \textbf{bold}, and second-best results are \underline{underlined}.}
\label{tab:gemini_judge_tldr}
\begin{tabular}{lcccc}
\toprule
\multirow{2}{*}{\textbf{Method}} 
& \multicolumn{2}{c}{\textbf{GPT-4o}} 
& \multicolumn{2}{c}{\textbf{Gemini-3.5-Flash}} \\
\cmidrule(lr){2-3} \cmidrule(lr){4-5}
& vs. chosen (\%) & vs. SFT (\%) & vs. chosen (\%) & vs. SFT (\%) \\
\midrule
SFT      & 46.5 & ---  & 48.7 & ---  \\
DPO      & 44.5 & 48.4 & 46.0 & 47.1 \\
DPO+NLL  & 55.2 & 60.3 & 59.0 & 61.8 \\
DPOP     & 52.3 & 56.0 & 58.1 & 58.7 \\
IPO      & 43.9 & 47.7 & 45.4 & 48.9 \\
APO-zero & \underline{60.5} & \underline{65.2} & \underline{63.7} & \underline{68.4} \\
Cal-DPO  & 49.1 & 54.7 & 52.3 & 53.5 \\
LCPO     & \textbf{68.4} & \textbf{74.8} & \textbf{71.9} & \textbf{76.7} \\
\bottomrule
\end{tabular}
\end{table}

\begin{table}[htbp]
\centering
\small
\caption{Cross-judge comparison on Anthropic-HH between GPT-4o and Gemini-3.5-Flash. Best results under each judge are in \textbf{bold}, and second-best results are \underline{underlined}.}
\label{tab:gemini_judge_hh}
\begin{tabular}{lcccc}
\toprule
\multirow{2}{*}{\textbf{Method}} 
& \multicolumn{2}{c}{\textbf{GPT-4o}} 
& \multicolumn{2}{c}{\textbf{Gemini-3.5-Flash}} \\
\cmidrule(lr){2-3} \cmidrule(lr){4-5}
& vs. chosen (\%) & vs. SFT (\%) & vs. chosen (\%) & vs. SFT (\%) \\
\midrule
SFT      & 40.5 & ---  & 45.1 & ---  \\
DPO      & 37.6 & 46.4 & 41.3 & 45.2 \\
DPO+NLL  & 44.6 & 52.8 & 48.5 & 53.6 \\
DPOP     & 43.4 & 51.3 & 46.1 & 50.7 \\
IPO      & 41.2 & 51.2 & 43.0 & 46.6 \\
APO-zero & \underline{46.8} & \underline{56.7} & \underline{49.2} & \underline{55.4} \\
Cal-DPO  & 40.0 & 50.5 & 42.8 & 47.1 \\
LCPO     & \textbf{49.2} & \textbf{60.6} & \textbf{53.4} & \textbf{61.5} \\
\bottomrule
\end{tabular}
\end{table}

Overall, the Gemini-3.5-Flash results closely mirror those obtained with GPT-4o. These judge-dependent shifts do not change the main qualitative conclusions: vanilla DPO underperforms stronger degeneration-mitigation methods, and LCPO consistently achieves the best overall performance. This cross-judge consistency provides additional evidence that our conclusions are not tied to a single evaluator.

\section{Further Discussions}

\subsection{Distinguishing Calibration-Free from Shift-Invariance}
\label{app:calibration_shift}

In this section, we clarify why \emph{calibration-free} is not the same notion as \emph{shift-invariance}. We also show that common-shift sensitivity is exactly what allows LCPO to provide an explicit corrective signal along the reward-level direction.

\paragraph{The reference-induced reward scale.}
For a fixed reference policy $\pi_{\mathrm{ref}}$, the implicit reward associated with a normalized policy $\pi_\theta$ is
\begin{equation}
r_\theta(x, y)=\beta \log \frac{\pi_\theta(y\mid x)}{\pi_{\mathrm{ref}}(y\mid x)}.
\label{eq:app_implicit_reward}
\end{equation}
Assuming the relevant probabilities are positive, this reward satisfies
\begin{equation}
\mathbb{E}_{y\sim\pi_{\mathrm{ref}}(\cdot\mid x)}\left[\exp\left(\frac{r_\theta(x, y)}{\beta}\right)\right]=1.
\label{eq:app_reward_normalization}
\end{equation}
Thus, once $\pi_\theta$ and $\pi_{\mathrm{ref}}$ are fixed, $r_\theta$ is determined. In particular, $r_\theta(x, y)=0$ if and only if $\pi_\theta(y\mid x)=\pi_{\mathrm{ref}}(y\mid x)$. Throughout this work, we use \emph{calibration-free} to mean that LCPO does not prescribe separately specified absolute target values for the chosen or rejected implicit rewards. Instead, LCPO constrains their relation on this reference-induced scale. This terminology does not mean that the constraint is invariant to an arbitrary additive shift of the implicit rewards.

\paragraph{Underlying reward shifts versus implicit reward shifts.}
The additive ambiguity of the underlying reward should be distinguished from a shift applied directly to the implicit reward in Equation~\ref{eq:app_implicit_reward}. Let $r(x, y)$ denote an underlying reward and define
\begin{equation}
Z(x)=\mathbb{E}_{y\sim\pi_{\mathrm{ref}}(\cdot\mid x)}\left[\exp\left(\frac{r(x, y)}{\beta}\right)\right].
\end{equation}
Its normalized implicit-reward representative is
\begin{equation}
r_\theta^*(x, y)=r(x, y)-\beta \log Z(x),
\end{equation}
which is consistent with Equation~(9) in the main text. If the underlying reward is shifted by a prompt-dependent constant, $r'(x, y)=r(x, y)+c(x)$, then
\begin{equation}
Z'(x)=\mathbb{E}_{y\sim\pi_{\mathrm{ref}}(\cdot\mid x)}\left[\exp\left(\frac{r'(x, y)}{\beta}\right)\right]
= e^{c(x)/\beta} Z(x),
\end{equation}
and therefore
\begin{equation}
r_\theta^{*\,\prime}(x, y)=r'(x, y)-\beta \log Z'(x)=r_\theta^*(x, y).
\end{equation}
Hence, underlying-reward shift ambiguity leaves the normalized implicit reward unchanged. By contrast, directly adding a nonzero constant to all implicit rewards for a prompt generally produces a quantity that no longer satisfies Equation~\ref{eq:app_reward_normalization}, and therefore no longer corresponds to the implicit reward of the same normalized policy. Thus, underlying-reward shift ambiguity should not be conflated with common-shift invariance of the observed implicit rewards.

\paragraph{Shift invariance and reward-level control.}
Consider a correction term $F(r_w, r_l)$ written in terms of the implicit rewards of one chosen and rejected response, where we use the shorthand
\[
r_w = r_\theta(x, y_w), \qquad r_l = r_\theta(x, y_l).
\]
Suppose that $F$ is invariant to their common additive shift:
\begin{equation}
F(r_w+c, r_l+c)=F(r_w, r_l)\qquad \text{for all } r_w, r_l, c\in\mathbb{R}.
\label{eq:app_shift_invariance}
\end{equation}
Taking $c=-r_l$ gives
\begin{equation}
F(r_w, r_l)=F(r_w-r_l, 0)=G(r_w-r_l)
\label{eq:app_margin_only}
\end{equation}
for some function $G$. Therefore, a shift-invariant correction term of this form can depend on the reward margin
\[
u_\theta(x, y_w, y_l)=r_\theta(x, y_w)-r_\theta(x, y_l),
\]
but not on the reward level
\[
v_\theta(x, y_w, y_l)=r_\theta(x, y_w)+r_\theta(x, y_l)
\]
when the margin is held fixed. When $F$ is differentiable, this implies
\begin{equation}
\left.\frac{\partial F}{\partial v_\theta}\right|_{u_\theta}=0.
\end{equation}
So it cannot provide an explicit restoring signal along the reward-level direction. This is exactly the sense in which strict common-shift invariance is incompatible with \emph{level-active} correction.

\paragraph{Shift sensitivity of LCPO.}
For a mini-batch $B$, define the batch-averaged chosen and rejected implicit rewards as
\begin{equation}
\bar r_w=\mathbb{E}_{(x,y_w,y_l)\sim B}[r_\theta(x, y_w)], \qquad
\bar r_l=\mathbb{E}_{(x,y_w,y_l)\sim B}[r_\theta(x, y_l)].
\end{equation}
Correspondingly, define the batch-averaged reward margin and reward level as
\begin{equation}
\bar u_\theta=\bar r_w-\bar r_l, \qquad
\bar v_\theta=\bar r_w+\bar r_l.
\end{equation}
Then the LCPO batch constraint residual in Equation~(26) can be written as
\begin{equation}
\Delta
=
\mathbb{E}_{(x,y_w,y_l)\sim B}\!\left[\gamma r_\theta(x, y_l)-r_\theta(x, y_w)\right]
=
\gamma \bar r_l-\bar r_w
=
-\frac{1-\gamma}{2}\bar v_\theta-\frac{1+\gamma}{2}\bar u_\theta.
\label{eq:app_lcpo_margin_level}
\end{equation}
Under a common shift of the observed implicit rewards, $\bar r_w\mapsto \bar r_w+c$ and $\bar r_l\mapsto \bar r_l+c$, the residual becomes
\begin{equation}
\Delta'=\Delta+(\gamma-1)c.
\label{eq:app_lcpo_shift}
\end{equation}
For $0<\gamma<1$, a common downward shift increases the constraint residual. Once the hinge is active, the LCPO penalty
\[
L_{\mathrm{pen}}(\theta)=\lambda \Delta
\]
has the following derivative along the batch-averaged reward-level direction when the batch-averaged margin is held fixed:
\begin{equation}
\left.\frac{\partial L_{\mathrm{pen}}}{\partial \bar v_\theta}\right|_{\bar u_\theta}
=
-\lambda \frac{1-\gamma}{2}.
\label{eq:app_level_gradient}
\end{equation}
Thus, the active penalty directly encourages an increase in the average reward level at fixed margin. This is a statement about the objective in margin--level coordinates; it does not by itself imply that every parameter update monotonically increases $\bar v_\theta$.

In summary, LCPO is calibration-free in the sense that it does not impose externally specified absolute reward targets on the chosen or rejected responses. At the same time, it is intentionally sensitive to the reference-relative level of the observed implicit rewards. This shift sensitivity is precisely what allows LCPO to provide an explicit level-wise correction when reward degeneration occurs.

\end{document}